\def\arxivauthors{%
  Kangye Ji\textsuperscript{1}\quad
  Yanze Zou\textsuperscript{1}\quad
  Hanyun Cui\textsuperscript{1}\quad
  Zhijian Fang\textsuperscript{1}\quad
  Yuzhi Huang\textsuperscript{1}\\
  Jingyan Jiang\textsuperscript{1,2}\quad
  Chenglei Wu\textsuperscript{2}\quad
  \setcounter{footnote}{1}%
  Yuan Meng\textsuperscript{1}\thanks{Corresponding authors.}\quad
  Zhi Wang\textsuperscript{1}\footnotemark[2]\\[3pt]
  \normalsize\textsuperscript{1}Tsinghua University\qquad
  \textsuperscript{2}Velabot AI\\[4pt]
  {\normalsize\urlstyle{rm}%
   \definecolor{projectblue}{HTML}{164A85}%
   \hypersetup{urlcolor=projectblue}%
   \url{https://ky-ji.github.io/oneflow/}}%
}

\documentclass[10pt,twocolumn,letterpaper]{article}

\ifdefined\arxivauthors
  \usepackage[pagenumbers]{cvpr}
\else
  \usepackage[review]{cvpr}
\fi

\newcommand{\method}{OneFlow}
\newcommand{\methodplus}{\method{}\texorpdfstring{\kern0.05em+}{+}}

\definecolor{yanzecolor}{RGB}{35,90,170}
\DeclareRobustCommand{\yanze}[1]{\textcolor{yanzecolor}{#1}}

\newcommand{\ciinterval}[2]{\yanze{[#1,\,#2]}}

\usepackage{pifont}
\newcommand{\circnum}[1]{\ding{\numexpr201+#1\relax}}

\usepackage{colortbl}
\usepackage{array}
\usepackage{siunitx}
\DeclareRobustCommand{\tablenumbf}{\bfseries}
\DeclareTextFontCommand{\texttablenumbf}{\tablenumbf}
\DeclareTextFontCommand{\tablemethod}{\bfseries}
\newcolumntype{R}{S[table-format=3.1]}
\newcolumntype{F}{S[table-format=2.0,round-precision=0]}
\usepackage{placeins}
\usepackage{multirow}
\usepackage{arydshln}
\AtBeginDocument{%
  \expandafter\let\csname endtabular*\endcsname\endtabular
}
\definecolor{headershade}{RGB}{241,244,247}
\colorlet{resultshade}{headershade}
\definecolor{bestresult}{HTML}{D5E1F0}
\definecolor{secondresult}{HTML}{EDF2F8}
\colorlet{ablationresult}{secondresult}
\DeclareRobustCommand{\resultranklegend}{%
  \begingroup\setlength{\fboxsep}{1pt}%
  \colorbox{bestresult}{best} and \colorbox{secondresult}{second-best}%
  \endgroup%
}
\newcolumntype{A}{R}
\newsavebox{\shadedtablemeasure}
\NewDocumentEnvironment{shadedtabular}{m m m +b}{%
  \sbox{\shadedtablemeasure}{\begin{tabular}{#3}#4\end{tabular}}%
  \addtolength{\tabcolsep}{\dimexpr(#1-\wd\shadedtablemeasure)/#2/2\relax}%
  \begin{tabular}{#3}#4\end{tabular}%
}{}
\newcommand{\resulttable}{%
  \renewcommand{\arraystretch}{1.06}%
  \setlength{\heavyrulewidth}{0.7pt}%
  \setlength{\lightrulewidth}{0.35pt}%
  \setlength{\cmidrulewidth}{0.3pt}%
  \setlength{\dashlinedash}{1.5pt}%
  \setlength{\dashlinegap}{1.5pt}%
}
\newcommand{\modelgroup}[2]{%
  \multicolumn{#1}{c}{\bfseries #2}\\
  \specialrule{0.3pt}{0pt}{0pt}
}

\definecolor{cvprblue}{RGB}{65,111,168}
\usepackage[pagebackref,breaklinks,colorlinks,allcolors=cvprblue]{hyperref}
\usepackage{rerunfilecheck}
\RerunFileCheck{\jobname.aux}{}{Rerun to get cross-references right.}
\renewcommand*{\backrefalt}[4]{%
  \ifnum#1>0\relax\unskip\unskip\nobreakspace\mbox{#2}\fi%
}

\def\confName{CVPR}
\def\confYear{2027}

\title{Parallelizing Flows for One-Pass Action Generation}
\ifdefined\arxivauthors
  \author{\arxivauthors}
  \renewcommand{\yanze}[1]{#1}
  
\fi

\begin{document}
\makeatletter
\g@addto@macro\@maketitle{%
  \begin{minipage}{\textwidth}
    \centering
    \includegraphics[width=\textwidth]{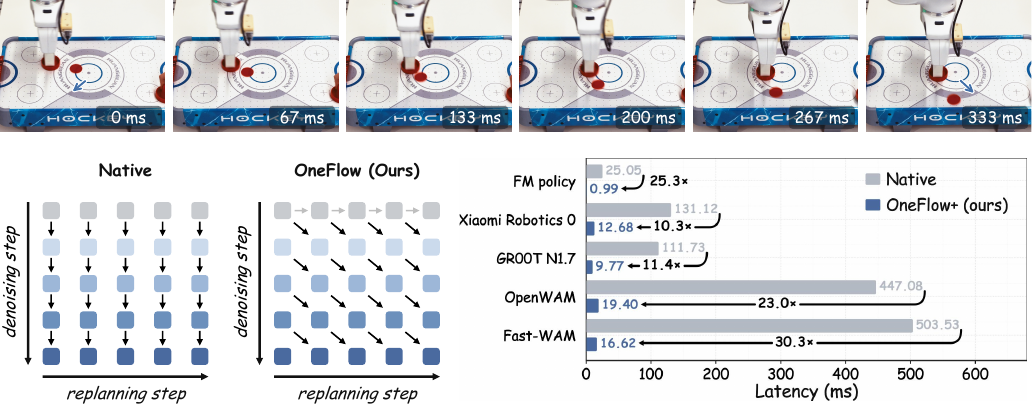}
    \captionof{figure}{\textbf{Top.} \methodplus{} enables a pretrained robot policy to perform highly responsive manipulation, such as playing hockey with a human partner.
    \textbf{Bottom left.} Denoising schedule of \method{}, which reorganizes denoising along diagonal paths, making it \emph{parallel within each forward pass and sequential across replanning steps}.
    \textbf{Bottom right.} With our execution engine, \methodplus{} achieves 10.3--30.3$\times$ end-to-end action-generation speedups over native implementations.}
    \label{fig:teaser}
  \end{minipage}\par\vspace{\baselineskip}%
}
\makeatother
\maketitle
\begin{abstract}
Flow-based robot policies generate high-quality actions, yet iterative denoising bottlenecks their closed-loop responsiveness.
Existing methods accelerate generation by reducing computation, sacrificing either generality or quality. We instead scale test-time computation within a single forward pass, denoising multiple timesteps in parallel.
Such parallelism, however, conflicts with the sequential nature of denoising. 
Our key insight is to amortize the sequential denoising process across replanning steps, enabling the parallel computation of successive action chunks within each forward pass. In this paper, we present OneFlow, a universal framework for one-pass action generation of any pretrained flow-based robot policy. Specifically, OneFlow maintains a rolling pipeline of action chunks at staggered noise levels. At each replanning step, it advances the chunks in parallel with a single forward pass, fully denoising the final chunk for execution.
As execution progresses, OneFlow introduces streaming alignment to slide the chunks along the advancing action horizon and parallel reconstruction to update them with the latest observation.
To further accelerate inference, we introduce a system-level execution engine optimized for our parallel denoising pipeline.
Experiments on RoboTwin, SimplerEnv, and RoboMimic demonstrate that OneFlow matches or exceeds multi-step task performance with a single forward pass across flow-matching policies, vision--language--action models, and world action models.
With the execution engine, OneFlow+ delivers up to 30$\times$ end-to-end action-generation speedups relative to native implementations, reducing latency to 9.77\,ms for GR00T N1.7 and 16.62\,ms for Fast-WAM.
\end{abstract}

\section{Introduction}
\label{sec:intro}

Flow-based policies have achieved strong performance in robot manipulation~\cite{hu2024adaflow,ding2025rfmp,zhang2025flowpolicy,yan2025maniflow,an2026tops}, with recent advances extending to generalist vision--language--action (VLA) models~\cite{black2025pi0,physicalintelligence2026pi07,cai2026xiaomi,fang2026molmoact2,yuan2026qwenrobotmanip} and world action models (WAMs) that jointly predict video and actions~\cite{ye2026dreamzero,guo2026xwam,wang2026openwam,liu2026agenticwam,sajnani2026uniwalm}.
However, these models typically generate action chunks through multiple sequential denoising steps, introducing inference latency that limits closed-loop responsiveness in dynamic and contact-rich tasks~\cite{black2025rtc,park2026reactive,zhou2026rollingwam}.

Existing methods primarily accelerate action generation by reducing computation.
Solver-based methods reduce the number of function evaluations through adaptive integration~\cite{fang2026probeflow,han2026adavla}, but discretization error~\cite{frans2025shortcut,geng2025meanflows} can degrade task performance in the few-step regime~\cite{sujit2026onestep}.
Distillation-based methods compress iterative denoising into fewer forward passes~\cite{prasad2024consistency,wang2024onedp}, at the cost of policy-specific training and potential optimization instability~\cite{li2026ofp}.
Cache-based methods reuse intermediate features~\cite{ji2026bac,ji2026sparseactiongen,ji2026testtimesparsity} or action states~\cite{duan2025rtidp,zuo2026deltaflow,oi2026actioncache} to reduce redundant computation, but approximation errors from aggressive reuse limit the achievable speedup.
This raises a question: \emph{is there a ``free lunch'' that retains the multi-pass quality of any pretrained flow policy at single-pass latency?}

Rather than reducing computation, our design philosophy is to \emph{scale test-time computation within a single forward pass} by denoising multiple timesteps in parallel.
Ideally, we seek a general, training-free, and model-agnostic paradigm that scales computation to improve performance without increasing latency.
However, such parallelism conflicts with the sequential nature of denoising, where each step depends on the output of the preceding one.
Existing parallel samplers~\cite{shih2023parallel,tang2024parataa,lu2025parasolver,huang2026ropa} iteratively refine the denoising trajectory to relax this dependency, but still require multiple forward passes per sample.

Our key insight is to \emph{amortize sequential denoising across replanning steps}, enabling the parallel computation of successive action chunks within each forward pass.
Building on this insight, we present \textbf{\method{}}, a universal framework for one-pass action generation with any pretrained flow-based robot policy.
Specifically, \method{} maintains a rolling denoising pipeline by reusing complete action chunks at staggered noise levels across replanning steps.
At each replanning step, \method{} advances these chunks in parallel with a single forward pass, producing a fully denoised chunk for execution.
Figure~\ref{fig:teaser} shows the shift from vertical to diagonal dependencies, with denoising \emph{parallel within each forward pass and sequential across replanning steps}.\looseness=-1

However, retained action chunks become temporally misaligned as the action horizon advances.
We therefore introduce \emph{streaming alignment}, which shifts each chunk by the number of executed actions and extends its tail at the same noise level to cover new action timesteps.
\emph{Parallel reconstruction} then jointly updates the aligned chunks using velocity predictions from a single forward pass conditioned on the latest observation.

From the action-level perspective, the pipeline progressively refines action generation through successive observations.
Earlier observations shape the action at higher noise levels, while closer observations guide its final refinements at lower noise levels.
This echoes a natural intuition for planning that a tentative plan comes into focus as the moment to act draws near.

Across RoboTwin, SimplerEnv, and RoboMimic, \method{} matches or exceeds multi-step task performance with one forward pass.
Our execution engine, optimized for the parallel denoising pipeline, enables \methodplus{} to deliver up to 30$\times$ end-to-end action-generation speedups over native implementations, reaching 9.77\,ms for GR00T N1.7 and 16.62\,ms for Fast-WAM.
We also design real-world tasks requiring rapid responses to moving objects, including hockey, where GR00T N1.7 with \methodplus{} returns 66\% of incoming pucks, compared with 6\% for Native.

Our contributions are as follows.
\begin{itemize}
    \item We introduce \method{}, a universal framework that enables one-pass action generation with any pretrained flow-based robot policy by parallelizing flows.
    \item We develop streaming alignment to slide retained chunks along the advancing action horizon and parallel reconstruction to update them under the latest observation.
    \item We demonstrate one-pass generation that matches or exceeds multi-step task performance across flow-matching policies, VLAs, and WAMs. With our execution engine, \methodplus{} achieves up to 30$\times$ end-to-end action-generation speedups over native implementations.
\end{itemize}

\begin{figure*}[t]
    \centering
    \includegraphics[width=\textwidth]{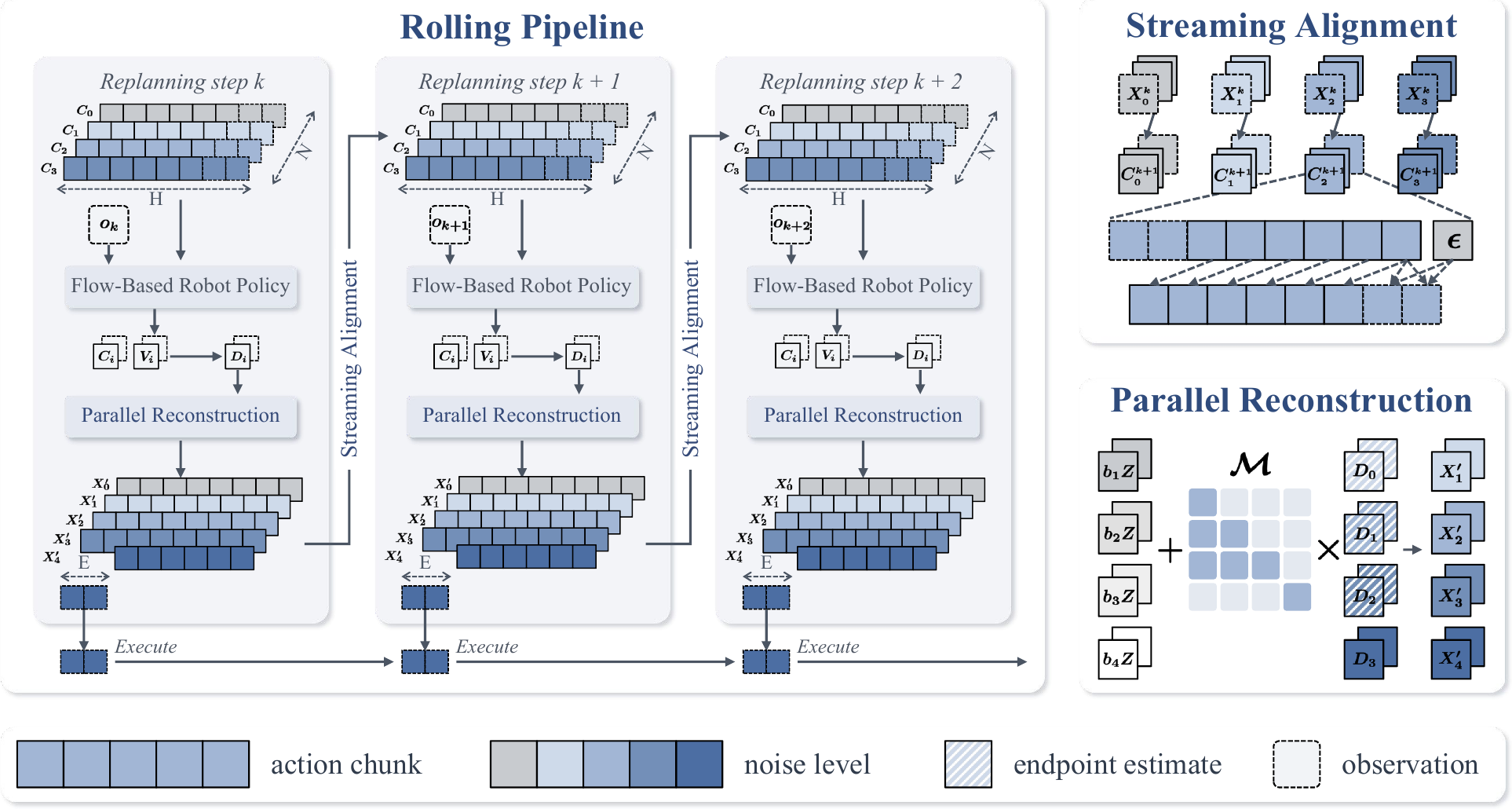}
    \caption{\textbf{Overview of \method{}.}
    We \emph{scale test-time computation within a single forward pass} by denoising rolling action chunks at staggered noise levels.
    At each replanning step, streaming alignment shifts and extends the chunks along the advancing action horizon.
    One batched forward pass predicts their velocities under the latest observation, and parallel reconstruction updates the intermediate chunks and produces one fully denoised output.
    The robot executes the first $E$ actions of this output and retains the updated intermediate chunks, making denoising \emph{parallel within each forward pass and sequential across replanning steps}.}
    \label{fig:overview}
\end{figure*}

\section{Related Work}
\label{sec:related_work}

\noindent\textbf{Flow-based Robot Policies.}
Flow matching~\cite{lipman2023flowmatching} learns vector fields from noise to actions, complementing diffusion-based policies~\cite{chi2023diffusionpolicy}.
Flow-based policies improve sampling through adaptive integration~\cite{hu2024adaflow}, action-space geometry~\cite{ding2025rfmp}, and consistency training~\cite{zhang2025flowpolicy,yan2025maniflow}.
Vision--language--action models combine flow-based action generation with pretrained vision--language representations~\cite{black2025pi0,physicalintelligence2026pi07,nvidia2025gr00t,cai2026xiaomi}, using compact backbones~\cite{shukor2025smolvla,reuss2025flower} or soft prompts for embodiment adaptation~\cite{zheng2025xvla}.
World action models incorporate video priors through joint video--action generation~\cite{ye2026dreamzero,wang2026openwam} or video co-training~\cite{yuan2026fastwam}.

\noindent\textbf{Efficient Action Generation.}
Methods reduce denoising steps through distillation~\cite{prasad2024consistency,wang2024onedp,li2026ofp}, one-step training~\cite{chen2026letitbesimple,zhou2026ucaflow,shao2026driftingheads,bukhari2026rmfp}, or adaptive integration~\cite{fang2026probeflow,han2026adavla}.
Warm starts initialize denoising from learned priors~\cite{jia2026a2a,an2026tops}, previous action sequences~\cite{duan2025rtidp,li2026ofp,zuo2026deltaflow}, or cached intermediate states~\cite{oi2026actioncache}.
Pruning reduces computation within a forward pass~\cite{yang2025efficientvla,ji2026sparseactiongen,ji2026testtimesparsity}, while caching reuses features across denoising steps or successive observations~\cite{ji2026bac,wang2026evo,liu2026realtimewam,li2026tvcache}.
Parallel diffusion samplers iteratively refine the denoising trajectory of each sample~\cite{shih2023parallel,chen2024parallelblocks,tang2024parataa,lu2025parasolver,huang2026ropa}, with ParaAnya caching network outputs across overlapping sampling windows~\cite{yu2026paraanya}.
\method{} reuses intermediate action chunks across replanning steps, updating them jointly in one forward pass per step after initialization.

\noindent\textbf{Streaming Robot Policies.}
Streaming policies are trained to interleave denoising and execution by denoising action chunks with different noise levels across positions~\cite{chen2024diffusionforcing,hoeg2024streaming,chen2025rnrdp}, with flow-based VLAs updating unfinished actions under new observations~\cite{lu2026faster,park2026reactive,xiong2026react}.
Rolling-WAM trains a joint denoiser on a window of video and action chunks at staggered noise levels and shifts that window by one chunk at each replanning step~\cite{zhou2026rollingwam}.
Other formulations learn flows along executable action trajectories~\cite{jiang2025streamingflow,jiang2026ssip,shi2026streamingvla}.
Training-free RTC applies prefix inpainting for asynchronous action generation~\cite{black2025rtc}.
Retaining complete intermediate action chunks, each at a single noise level, allows \method{} to apply pretrained policies without retraining.

\section{Methodology}
\label{sec:method}

\method{} reuses action chunks at staggered denoising steps for one-pass generation after initialization.
As shown in Figure~\ref{fig:overview}, streaming alignment shifts and extends chunks along the advancing horizon, parallel reconstruction updates them under the latest observation, and an execution engine accelerates this computation.

\subsection{Preliminaries}
\label{sec:preliminaries}

\paragraph{Flow-Based Robot Policies.}
Given an observation $o$, a pretrained flow policy generates an action chunk $A\in\mathbb{R}^{H\times d}$, where $H$ is the prediction horizon and $d$ is the action dimension.
It predicts a velocity $v_\theta(X,t,o)$ for an intermediate action chunk $X$ at denoising time $t$~\cite{lipman2023flowmatching,hu2024adaflow}.
We parameterize denoising from a source sample at $t=0$ to an action chunk at $t=1$ and discretize it into $N$ subintervals, with $0=t_0<\cdots<t_N=1$.
Sequential Euler sampling draws $X_0\sim p_{\mathrm{src}}$ from the source distribution and updates
\begin{equation}
    X_{i+1}=X_i+h_i v_\theta(X_i,t_i,o),
    \qquad h_i=t_{i+1}-t_i.
    \label{eq:sequential_sampling}
\end{equation}
Each velocity depends on the preceding update, so reaching $A=X_N$ requires $N$ sequential forward passes.
The remaining denoising time is $r_i=1-t_i$.

\paragraph{Receding-Horizon Execution.}
At replanning step $k$, the policy generates an action chunk $A_k$ conditioned on the latest observation $o_k$.
The robot executes the first $E$ actions before receiving the next observation and replanning, with $1\leq E<H$.
Successive action horizons therefore overlap by $H-E$ control steps.
We exploit this overlap to reuse intermediate action chunks.

\subsection{Rolling Pipeline}
\label{sec:streaming_pipeline}

At replanning step $k$, we maintain $N+1$ complete action chunks at staggered denoising steps:
\begin{equation}
    \mathcal{X}_k=\{X_i^{k}\}_{i=0}^{N},
    \qquad X_i^{k}\in\mathbb{R}^{H\times d}.
    \label{eq:pipeline_states}
\end{equation}
The superscript $k$ indexes replanning steps and the subscript $i$ identifies denoising time $t_i$, while positions within each chunk index control timesteps.
The source $X_0^{k}$ and intermediate chunks $X_1^{k},\ldots,X_{N-1}^{k}$ are retained to form candidates for the next replanning step, while $X_N^{k}$ provides the denoised output.
Each chunk has a single noise level, matching the pretrained policy input without changes to the \mbox{architecture or weights}.

We initialize with the native sampler in Eq.~\ref{eq:sequential_sampling}, retaining $X_0,\ldots,X_N$.
At subsequent replanning steps, streaming alignment shifts and extends the retained chunks to the current horizon, producing candidates $C_0^{k},\ldots,C_{N-1}^{k}$.
One batched forward pass predicts their velocities under $o_k$, which parallel reconstruction uses to produce $\mathcal{X}_k$.
We retain $\mathcal{X}_k$ and execute the first $E$ actions of $A_k=X_N^{k}$.
Each $C_i^{k}$ reuses $X_i^{k-1}$, and its velocity helps reconstruct $X_{i+1}^{k}$.
Denoising is therefore \emph{parallel within each forward pass and sequential across replanning steps}.

\subsection{Streaming Alignment}
\label{sec:streaming_alignment}

\paragraph{Shifting the Action Chunks.}
To align retained chunks with the current horizon, we shift the remaining $H-E$ action vectors and their source $Z_{k-1}=X_0^{k-1}$ together, keeping each vector paired with its original noise.
Appending fresh noise $\epsilon_k\in\mathbb{R}^{E\times d}$ gives
\begin{equation}
    Z_k=Z_{k-1}[E:H]\mathbin{\Vert}\epsilon_k,
    \label{eq:source_alignment}
\end{equation}
where $X[a:b]$ selects action vectors at zero-based indices $a,\ldots,b-1$, and $\Vert$ concatenates along the action horizon.

\paragraph{Extending the Action Chunks.}
Shifting exposes $E$ new positions in each chunk.
We fill them using the final action vector, first subtracting its scaled source:
\begin{equation}
    R_{k-1,i}=X_i^{k-1}[H-1]-r_i Z_{k-1}[H-1].
    \label{eq:tail_residual}
\end{equation}
We repeat this residual $R_{k-1,i}\in\mathbb{R}^{d}$ across the new positions and add fresh noise at the same scale $r_i$:
\begin{equation}
    C_i^{k}=X_i^{k-1}[E:H]\mathbin{\Vert}
    \bigl(\mathbf{1}_E R_{k-1,i}^{\top}+r_i\epsilon_k\bigr),
    \label{eq:streaming_alignment}
\end{equation}
where $\mathbf{1}_E$ is a column vector of ones.
We use the same $\epsilon_k$ for all chunks, giving $C_0^{k}=Z_k$ at the source boundary.

\subsection{Parallel Reconstruction}
\label{sec:parallel_reconstruction}

Alignment corrects the horizon, but the retained chunks still reflect earlier observations.
Parallel reconstruction updates them under $o_k$ and propagates these corrections to later replanning steps.
For a fixed $k$, let $C_i=C_i^{k}$ and $X_i'=X_i^{k}$ denote the aligned candidate and updated chunk at $t_i$.
Using velocities from one batched forward pass, we extrapolate each candidate over the remaining time $r_i$ to estimate its denoised endpoint $D_i$, for $i=0,\ldots,N-1$:
\begin{equation}
    V_i=v_\theta(C_i,t_i,o_k),
    \qquad D_i=C_i+r_iV_i,
    \label{eq:endpoint_prediction}
\end{equation}

Independent Euler updates $C_i+h_iV_i$ advance each candidate from its own aligned state.
To propagate corrections across denoising times, we instead start at $X_0'=C_0$ and reconstruct each chunk from its updated predecessor $X_i'$.
We keep $D_i$ fixed under a \emph{local fixed-endpoint approximation}, avoiding another network evaluation at $X_i'$.
The resulting direction $(D_i-X_i')/r_i$ gives the Euler update:
\begin{equation}
    \begin{aligned}
        X_{i+1}'&=X_i'+\frac{h_i}{r_i}(D_i-X_i')\\
        &=\alpha_iX_i'+(1-\alpha_i)D_i,
    \end{aligned}
    \label{eq:affine_reconstruction}
\end{equation}
\nopagebreak[4]
where $\alpha_i=1-h_i/r_i=r_{i+1}/r_i$.
This update moves $X_i'$ a fraction $h_i/r_i$ toward $D_i$.
All $D_i$ come from one forward pass, so unrolling the recurrence allows parallel evaluation.

Unrolling Eq.~\ref{eq:affine_reconstruction} gives $X_i'=b_iZ+\sum_{j=0}^{N-1}\mathcal{M}_{ij}D_j$ for $i=1,\ldots,N$, a weighted sum of the source $Z=C_0$ and endpoint estimates.
The source weights are $b_i=\prod_{\ell=0}^{i-1}\alpha_\ell$, and the endpoint weights form a lower-triangular matrix $\mathcal{M}\in\mathbb{R}^{N\times N}$.
Both depend only on the denoising grid, so we precompute them and reconstruct all chunks with one matrix product, as detailed in Section~\ref{sec:supp_reconstruction}.
Since $r_N=0$, the final weight $\alpha_{N-1}=0$ gives $A_k=X_N'=D_{N-1}$, matching independent updates for identical candidates.
The reconstructed intermediate chunks carry observation corrections into later replanning steps.

\newsavebox{\mfpresultstable}
\begin{table*}[t]
\centering
\begingroup
\small
\setlength{\tabcolsep}{2pt}
\resulttable
\def\mfpresultstabular{%
\begin{tabular}{lcFF*{5}{R}A*{5}{R}A}
\toprule
& & \multicolumn{2}{c}{\textbf{NFE}} & \multicolumn{6}{c}{\textbf{State}} & \multicolumn{6}{c}{\textbf{RGB}} \\
\cmidrule(lr){3-4}\cmidrule(lr){5-10}\cmidrule(lr){11-16}
\multicolumn{1}{c}{\multirow{-2}{*}{Method}} & \multicolumn{1}{c}{\multirow{-2}{*}{$N$}} & {State} & {RGB}
& {Lift} & {Can} & {Square} & {Hang} & {Transport} & {\textbf{Avg.}}
& {Lift} & {Can} & {Square} & {Hang} & {Transport} & {\textbf{Avg.}} \\
\midrule
Native & 1 & 1 & 1 & 4.0 & 78.0 & 62.0 & 16.0 & 0.0 & 32.0 & 4.0 & \cellcolor{bestresult} 100.0 & 86.0 & 18.0 & 10.0 & 43.6 \\
Native & 10 & 10 & 10 & 86.0 & 84.0 & \cellcolor{bestresult} 68.0 & 26.0 & 2.0 & 53.2 & \cellcolor{bestresult} 100.0 & \cellcolor{bestresult} 100.0 & 86.0 & 14.0 & 6.0 & 61.2 \\
\hdashline
ParaSolver & 10 & 11.448186046511628 & 12.0 & 86.0 & 84.0 & 64.0 & 28.0 & 4.0 & 53.2 & \cellcolor{bestresult} 100.0 & \cellcolor{secondresult} 94.0 & 86.0 & 6.0 & 18.0 & 60.8 \\
ParaDiGMS & 10 & 8.245426356589148 & 9.313178294573643 & 86.0 & 84.0 & \cellcolor{bestresult} 68.0 & 20.0 & 4.0 & 52.4 & \cellcolor{bestresult} 100.0 & \cellcolor{bestresult} 100.0 & 86.0 & 4.0 & 14.0 & 60.8 \\
RTI-DP & 3 & 3 & 3 & \cellcolor{secondresult} 94.0 & 84.0 & \cellcolor{bestresult} 68.0 & 12.0 & 2.0 & 52.0 & \cellcolor{bestresult} 100.0 & \cellcolor{bestresult} 100.0 & 84.0 & 16.0 & \cellcolor{bestresult} 22.0 & 64.4 \\
A2A & 1 & 1 & 1 & 64.0 & 74.0 & \cellcolor{bestresult} 68.0 & 8.0 & \cellcolor{bestresult} 12.0 & 45.2 & \cellcolor{bestresult} 100.0 & 90.0 & \cellcolor{secondresult} 88.0 & \cellcolor{bestresult} 26.0 & 10.0 & 62.8 \\
SFP & 1 & 4 & 4 & \cellcolor{bestresult} 100.0 & 18.0 & 4.0 & 0.0 & 0.0 & 24.4 & \cellcolor{secondresult} 98.0 & 78.0 & 84.0 & 4.0 & 6.0 & 54.0 \\
\hdashline
\tablemethod{\method{}} & 8 & 1 & 1 & 91.3 & \cellcolor{bestresult} 87.3 & 65.3 & \cellcolor{bestresult} 56.0 & 6.7 & \cellcolor{bestresult} 61.3 & \cellcolor{bestresult} 100.0 & \cellcolor{bestresult} 100.0 & \cellcolor{bestresult} 89.3 & \cellcolor{secondresult} 20.0 & 14.0 & \cellcolor{secondresult} 64.7 \\
\tablemethod{\methodplus{}} & 8 & 1 & 1 & 92.0 & \cellcolor{secondresult} 86.7 & \cellcolor{secondresult} 66.0 & \cellcolor{secondresult} 52.7 & \cellcolor{secondresult} 8.0 & \cellcolor{secondresult} 61.1 & \cellcolor{bestresult} 100.0 & \cellcolor{bestresult} 100.0 & \cellcolor{secondresult} 88.0 & 18.0 & \cellcolor{secondresult} 19.3 & \cellcolor{bestresult} 65.1 \\
\bottomrule
\end{tabular}%
}
\sbox{\mfpresultstable}{\mfpresultstabular}
\addtolength{\tabcolsep}{\dimexpr(\textwidth-\wd\mfpresultstable)/32\relax}
\sbox{\mfpresultstable}{\mfpresultstabular}
\begin{minipage}{\wd\mfpresultstable}
\captionsetup{skip=4pt,justification=raggedright,singlelinecheck=false}
\caption{\textbf{Flow-matching policies on RoboMimic.}
Success rates (\%, $\uparrow$) with state and RGB observations.
Hang denotes Tool Hang.
The \resultranklegend{} values per column are highlighted.}
\label{tab:mfp_results}
\usebox{\mfpresultstable}
\end{minipage}
\endgroup
\end{table*}

\subsection{System-Level Execution Engine}
\label{sec:execution_engine}

\looseness=-1
Having reduced each replanning step to a single forward pass, we now explore the limits of inference speed.
The rolling pipeline facilitates system-level acceleration by preserving a static computation graph with fixed tensor shapes after initialization.
At each replanning step, all $N$ parallel chunks also share the same observation, allowing observation-dependent computation to be reused.

Our execution engine exploits these properties at three levels.
\circnum{1}~\textbf{Runtime.} We capture the computation graph as CUDA graphs, replay it with reused buffers, and streamline CPU--GPU transfers.
\circnum{2}~\textbf{Shared computation.} We precompute quantities that depend only on the denoising grid and compute observation-dependent conditioning features once per replanning step.
\circnum{3}~\textbf{Kernels.} We fuse adjacent operations in the batched computation and autotune the resulting kernels for each workload.
We denote \method{} equipped with this engine as \methodplus{}.

\section{Experiments}
\label{sec:experiments}

In this section, we conduct experiments to evaluate whether \method{} retains multi-step task performance at single-pass latency across pretrained flow-based policies, and whether the reduced latency enables responsive manipulation in dynamic real-world tasks.

\newsavebox{\vlaresultstable}
\begin{table*}[t]
\centering
\begingroup
\small
\setlength{\tabcolsep}{1.5pt}
\resulttable
\def\vlaresultstabular{%
\begin{tabular}{lcF*{14}{R}A}
\toprule
& & & \multicolumn{6}{c}{\textbf{Google Robot}} & \multicolumn{8}{c}{\textbf{WidowX}} & \\
\cmidrule(lr){4-9}\cmidrule(lr){10-17}
\multicolumn{1}{c}{Method} & \multicolumn{1}{c}{$N$} & \multicolumn{1}{c}{NFE} & \multicolumn{3}{c}{VM} & \multicolumn{3}{c}{VA} & \multicolumn{2}{c}{Spoon} & \multicolumn{2}{c}{Carrot} & \multicolumn{2}{c}{Stack} & \multicolumn{2}{c}{Eggplant} & \multicolumn{1}{c}{\textbf{Avg.}} \\
\cmidrule(lr){4-6}\cmidrule(lr){7-9}\cmidrule(lr){10-11}\cmidrule(lr){12-13}\cmidrule(lr){14-15}\cmidrule(lr){16-17}
 &  &  & {Coke} & {Move} & {Drawer} & {Coke} & {Move} & {Drawer} & {Grasp} & {Success} & {Grasp} & {Success} & {Grasp} & {Success} & {Grasp} & {Success} &  \\
\midrule
\modelgroup{18}{Xiaomi Robotics 0}
Native & 1 & 1 & 99 & 88.75 & 64.81 & 81.94 & 71.50 & 56.349206349206 & \cellcolor{bestresult} 86.11 & 74.31 & \cellcolor{secondresult} 72.22 & 27.78 & 93.06 & 80.56 & 86.11 & 65.28 & 72.032323900379 \\
Native & 5 & 5 & \cellcolor{secondresult} 99.33 & \cellcolor{bestresult} 92.08 & \cellcolor{secondresult} 74.54 & 83.39 & 74.67 & 59.79 & 81.25 & 69.44 & \cellcolor{secondresult} 72.22 & 20.83 & \cellcolor{secondresult} 95.14 & 77.78 & 86.11 & 75 & 74.010481802148 \\
\hdashline
ParaSolver & 5 & 7 & \cellcolor{bestresult} 100 & 90 & 72.69 & 83.52 & 73.33 & 60.58 & 82.64 & 69.44 & \cellcolor{secondresult} 72.22 & 23.61 & \cellcolor{bestresult} 97.22 & 80.56 & 90.28 & 74.31 & 74.005908957298 \\
ParaSolver & 5 & 1 & 96.33 & 79.58 & 68.06 & 85.21 & 69 & 53.97 & 69.44 & 64.58 & 68.75 & 55.56 & 71.53 & 55.56 & \cellcolor{secondresult} 93.75 & \cellcolor{secondresult} 81.25 & 71.651214526215 \\
ParaDiGMS & 5 & 6 & \cellcolor{bestresult} 100 & 88.33 & 71.76 & 82.79 & 73 & \cellcolor{secondresult} 61.64 & 84.03 & 71.53 & 70.14 & 23.61 & 94.44 & 77.08 & 90.28 & 76.39 & 73.775446261557 \\
ParaDiGMS & 5 & 1 & 96.67 & 82.08 & 68.98 & 85.09 & 69.17 & 55.56 & 70.14 & 63.19 & 68.06 & 55.56 & 69.44 & 56.25 & 92.36 & 79.17 & 72.018845866068 \\
RTI-DP & 1 & 1 & 1.33 & 23.75 & 14.81 & 2.67 & 12.83 & 26.72 & 74.31 & 65.28 & 70.83 & \cellcolor{bestresult} 66.67 & 86.11 & \cellcolor{secondresult} 82.64 & 92.36 & 79.86 & 33.661228689006 \\
\hdashline
\tablemethod{\method{}} & 5 & 1 & \cellcolor{bestresult} 100 & \cellcolor{secondresult} 90.42 & \cellcolor{bestresult} 77.31 & \cellcolor{secondresult} 87.03 & \cellcolor{secondresult} 75.50 & \cellcolor{bestresult} 65.08 & \cellcolor{secondresult} 85.42 & \cellcolor{secondresult} 76.39 & \cellcolor{bestresult} 75.69 & \cellcolor{secondresult} 63.89 & 93.06 & \cellcolor{bestresult} 85.42 & \cellcolor{bestresult} 95.83 & \cellcolor{bestresult} 88.89 & \cellcolor{bestresult} 81.253183287906 \\
\tablemethod{\methodplus{}} & 5 & 1 & 99 & 89.583333333333 & \cellcolor{bestresult} 77.314814814815 & \cellcolor{bestresult} 87.878787878788 & \cellcolor{bestresult} 77.50 & 61.111111111111 & \cellcolor{bestresult} 86.111111111111 & \cellcolor{bestresult} 79.861111111111 & \cellcolor{bestresult} 75.694444444444 & 54.861111111111 & 88.194444444444 & 80.555555555556 & 88.194444444444 & 78.472222222222 & \cellcolor{secondresult} 79.188949682005 \\
\midrule
\modelgroup{18}{GR00T N1.7}
Native & 1 & 1 & 85.33 & \cellcolor{bestresult} 92.50 & 41.20 & 78.545454545455 & \cellcolor{bestresult} 87.50 & 4.50 & 61.11 & 39.58 & 32.64 & 27.78 & 31.94 & \cellcolor{secondresult} 18.75 & \cellcolor{bestresult} 64.58 & 52.08 & 54.802853268131 \\
Native & 4 & 4 & \cellcolor{secondresult} 91.33 & \cellcolor{bestresult} 92.50 & \cellcolor{secondresult} 48.148148148148 & 85.33 & 86.83 & 16.93 & 70.83 & 47.92 & 36.81 & 32.64 & 45.14 & 18.06 & \cellcolor{bestresult} 64.58 & \cellcolor{bestresult} 58.33 & 59.865299823633 \\
\hdashline
ParaSolver & 4 & 5 & 90 & \cellcolor{secondresult} 92.08 & 46.76 & \cellcolor{bestresult} 86.42 & 85.83 & 17.20 & 65.28 & 45.83 & \cellcolor{secondresult} 40.28 & 31.94 & \cellcolor{secondresult} 47.22 & 13.89 & \cellcolor{secondresult} 63.89 & \cellcolor{secondresult} 56.25 & 58.803715060660 \\
ParaSolver & 4 & 1 & 37.67 & 28.75 & 26.851851851852 & 29.33 & 28.50 & 11.64 & 36.81 & 22.22 & 36.81 & 26.39 & 24.31 & 3.47 & 18.06 & 11.11 & 23.348655202822 \\
ParaDiGMS & 4 & 5 & 89.67 & 90.83 & \cellcolor{bestresult} 49.54 & \cellcolor{secondresult} 85.58 & 87 & 19.84 & 63.19 & 47.92 & \cellcolor{bestresult} 40.97 & 33.33 & \cellcolor{bestresult} 50 & 18.06 & 63.19 & 54.86 & 59.786562717118 \\
ParaDiGMS & 4 & 1 & 37.67 & 28.75 & 26.851851851852 & 29.33 & 28.50 & 11.64 & 36.81 & 22.22 & 36.81 & 26.39 & 24.31 & 3.47 & 18.06 & 11.11 & 23.348655202822 \\
RTI-DP & 1 & 1 & 23.67 & 16.67 & 30.09 & 9.33 & 18 & \cellcolor{bestresult} 38.62 & 61.81 & 51.39 & 9.03 & 8.33 & 0 & 0 & 6.94 & 0.69 & 20.188455320400 \\
\hdashline
\tablemethod{\method{}} & 4 & 1 & \cellcolor{bestresult} 94.33 & 90 & 47.22 & \cellcolor{secondresult} 85.58 & \cellcolor{secondresult} 87.33 & \cellcolor{secondresult} 29.10 & \cellcolor{bestresult} 75.69 & \cellcolor{secondresult} 54.17 & \cellcolor{bestresult} 40.97 & \cellcolor{bestresult} 38.89 & 43.06 & \cellcolor{bestresult} 20.14 & 63.19 & \cellcolor{bestresult} 58.33 & \cellcolor{bestresult} 62.467889877612 \\
\tablemethod{\methodplus{}} & 4 & 1 & \cellcolor{bestresult} 94.333333333333 & \cellcolor{bestresult} 92.50 & 47.685185185185 & 85.333333333333 & 84.833333333333 & 26.455026455026 & \cellcolor{secondresult} 75.000000000000 & \cellcolor{bestresult} 61.111111111111 & \cellcolor{secondresult} 40.277777777778 & \cellcolor{secondresult} 38.194444444444 & 32.638888888889 & 15.277777777778 & \cellcolor{bestresult} 64.583333333333 & \cellcolor{secondresult} 56.25 & \cellcolor{secondresult} 62.140579071135 \\
\bottomrule
\end{tabular}%
}
\sbox{\vlaresultstable}{\vlaresultstabular}
\addtolength{\tabcolsep}{\dimexpr(\textwidth-\wd\vlaresultstable)/36\relax}
\sbox{\vlaresultstable}{\vlaresultstabular}
\addtolength{\tabcolsep}{\dimexpr(\textwidth-\wd\vlaresultstable)/36\relax}
\sbox{\vlaresultstable}{\vlaresultstabular}
\begin{minipage}{\wd\vlaresultstable}
\captionsetup{skip=4pt,justification=raggedright,singlelinecheck=false}
\caption{\textbf{VLA performance on SimplerEnv.}
We report success rates for Google Robot and grasp and success rates for WidowX (\%, $\uparrow$).
Avg. equally weights mean success on Google Robot VM, Google Robot VA, and WidowX.
Within each model, the \resultranklegend{} values per column are highlighted.}
\label{tab:vla_results}
\usebox{\vlaresultstable}
\end{minipage}
\endgroup
\end{table*}

\newsavebox{\wamresultstable}
\begin{table}[t]
\centering
\begingroup
\small
\setlength{\tabcolsep}{4pt}
\resulttable
\def\wamresultstabular{%
\begin{tabular}{lcFRRA}
\toprule
Method & {$N$} & {NFE} & {Clean} & {Randomized} & {\textbf{Avg.}} \\
\midrule
\modelgroup{6}{Fast-WAM}
Native & 1 & 1 & 41.24 & 40.38 & 40.81 \\
Native & 10 & 10 & 89.68 & 89.10 & 89.39 \\
\hdashline
\tablemethod{\method{}} & 10 & 1 & \cellcolor{secondresult} 91.14 & \cellcolor{secondresult} 90.82 & \cellcolor{secondresult} 90.98 \\
\tablemethod{\methodplus{}} & 10 & 1 & \cellcolor{bestresult} 91.32 & \cellcolor{bestresult} 90.88 & \cellcolor{bestresult} 91.10 \\
\midrule
\modelgroup{6}{OpenWAM}
Native & 1 & 1 & 49.50 & 47.26 & 48.38 \\
Native & 10 & 10 & 83.28 & 80.98 & 82.13 \\
\hdashline
\tablemethod{\method{}} & 10 & 1 & \cellcolor{bestresult} 88.84 & \cellcolor{bestresult} 87.82 & \cellcolor{bestresult} 88.33 \\
\tablemethod{\methodplus{}} & 10 & 1 & \cellcolor{secondresult} 87.66 & \cellcolor{secondresult} 87.24 & \cellcolor{secondresult} 87.45 \\
\bottomrule
\end{tabular}%
}
\sbox{\wamresultstable}{\wamresultstabular}
\addtolength{\tabcolsep}{\dimexpr(\columnwidth-\wd\wamresultstable)/12\relax}
\sbox{\wamresultstable}{\wamresultstabular}
\begin{minipage}{\wd\wamresultstable}
\captionsetup{skip=4pt,justification=raggedright,singlelinecheck=false}
\caption{\textbf{WAMs on RoboTwin~2.0.}
Success rates (\%, $\uparrow$) over 50 tasks in clean and randomized settings.
The \resultranklegend{} rates per model and column are highlighted.}
\label{tab:wam_results}
\usebox{\wamresultstable}
\end{minipage}
\endgroup
\end{table}

\newsavebox{\hardwareablationtable}
\begin{table*}[t]
\centering
\begingroup
\small
\setlength{\tabcolsep}{3.15pt}
\resulttable
\sbox{\hardwareablationtable}{%
\begin{tabular}{l*{5}{S[table-format=3.2,round-precision=2]S[table-format=2.1,table-space-text-post={\,$\times$}]}}
\toprule
& \multicolumn{2}{c}{\textbf{FM policies}}
& \multicolumn{2}{c}{\textbf{XR0}}
& \multicolumn{2}{c}{\textbf{GR00T N1.7}}
& \multicolumn{2}{c}{\textbf{OpenWAM}}
& \multicolumn{2}{c}{\textbf{Fast-WAM}} \\
\cmidrule(lr){2-3}\cmidrule(lr){4-5}\cmidrule(lr){6-7}\cmidrule(lr){8-9}\cmidrule(lr){10-11}
\multicolumn{1}{c}{\multirow{-2}{*}{Configuration}}
& {\footnotesize Latency $\downarrow$} & {\footnotesize Speedup $\uparrow$}
& {\footnotesize Latency $\downarrow$} & {\footnotesize Speedup $\uparrow$}
& {\footnotesize Latency $\downarrow$} & {\footnotesize Speedup $\uparrow$}
& {\footnotesize Latency $\downarrow$} & {\footnotesize Speedup $\uparrow$}
& {\footnotesize Latency $\downarrow$} & {\footnotesize Speedup $\uparrow$} \\
\midrule
Native & 25.0487665 & 1.0{\,$\times$} & 131.119089 & 1.0{\,$\times$} & 111.728211 & 1.0{\,$\times$} & 447.0768865 & 1.0{\,$\times$} & 503.5291385 & 1.0{\,$\times$} \\
\hdashline
\rowcolor{ablationresult}
\method{} & 12.169776500000001 & 2.058276624882963{\,$\times$} & 69.8042085 & 1.8783837223797186{\,$\times$} & 57.9494505 & 1.9280288257435678{\,$\times$} & 110.624094 & 4.041406083741577{\,$\times$} & 103.2030825 & 4.879012586663776{\,$\times$} \\
+ CUDA graphs & 3.663709 & 6.836996742918174{\,$\times$} & 28.9063935 & 4.535989209446{\,$\times$} & 20.6343515 & 5.414670337470988{\,$\times$} & 74.8251595 & 5.974954005945019{\,$\times$} & 52.1489975 & 9.655586159638064{\,$\times$} \\
+ Invariant precomputation & 3.6103435 & 6.938056309600458{\,$\times$} & 28.937417500000002 & 4.531126144895272{\,$\times$} & 19.906814 & 5.61256115619506{\,$\times$} & 50.143628500000005 & 8.91592610813954{\,$\times$} & 42.2517445 & 11.917357364972231{\,$\times$} \\
+ I/O optimization & 2.0230775000000003 & 12.381516031887061{\,$\times$} & 24.8864395 & 5.268696190951703{\,$\times$} & 16.80457 & 6.6486801506971025{\,$\times$} & 38.5967775 & 11.583269782043333{\,$\times$} & 34.839681 & 14.452748247034753{\,$\times$} \\
+ Operator fusion & 1.2244045 & 20.457917706117545{\,$\times$} & 13.227380499999999 & 9.912702594440374{\,$\times$} & 10.1199795 & 11.040359419700406{\,$\times$} & 19.616328000000003 & 22.79105888217203{\,$\times$} & 16.810276 & 29.95365087997365{\,$\times$} \\
\rowcolor{ablationresult}
+ Kernel autotuning & 0.989649 & 25.310758157690252{\,$\times$} & 12.683854499999999 & 10.337479746397282{\,$\times$} & 9.769201500000001 & 11.43678027318814{\,$\times$} & 19.397095 & 23.048651692431264{\,$\times$} & 16.620406 & 30.295838651594913{\,$\times$} \\
\bottomrule
\end{tabular}%
}
\begin{minipage}{\wd\hardwareablationtable}
\captionsetup{skip=4pt,justification=raggedright,singlelinecheck=false}
\caption{\textbf{Action-generation latency with cumulative optimizations.}
Median latency (ms) on an A100 and speedup over Native with successive optimizations.
Highlighted rows mark \method{} and \methodplus{}.
XR0 denotes Xiaomi Robotics 0. FM uses RGB observations.}
\label{tab:hardware_ablation}
\usebox{\hardwareablationtable}
\end{minipage}
\endgroup
\end{table*}

\subsection{Experimental Setup}
\label{sec:experimental_setup}

\paragraph{Policies and benchmarks.}
We test flow-matching (FM) policies~\cite{pan2025noising} with an MLP backbone and state or RGB observations on five RoboMimic tasks~\cite{mandlekar2022robomimic}.
We evaluate Xiaomi Robotics 0 (XR0)~\cite{cai2026xiaomi} and GR00T N1.7~\cite{nvidia2026gr00tn17} on SimplerEnv~\cite{li2024simpler}, covering Google Robot under Visual Matching (VM) and Variant Aggregation (VA) and four WidowX tasks.
We test Fast-WAM~\cite{yuan2026fastwam} and OpenWAM~\cite{wang2026openwam} on all 50 RoboTwin~2.0 tasks~\cite{chen2025robotwin} under clean and randomized conditions.\looseness=-1

\paragraph{Comparisons.}
We evaluate the original sampler of each policy (Native) with single- and multi-step denoising.
We compare training-free samplers ParaDiGMS~\cite{shih2023parallel}, ParaSolver~\cite{lu2025parasolver}, and RTI-DP~\cite{duan2025rtidp} on FM policies and VLAs, including one-pass ParaDiGMS and ParaSolver on VLAs.
On RoboMimic, trained baselines Action-to-Action Flow Matching (A2A)~\cite{jia2026a2a} and Streaming Flow Policy (SFP)~\cite{jiang2025streamingflow} share a common MLP backbone.\looseness=-1

\paragraph{Inference settings.}
\methodplus{} combines \method{} with the execution engine in Section~\ref{sec:execution_engine}.
Both reuse pretrained checkpoints without retraining.
Prediction and execution horizons are $(H,E)=(16,4)$ on RoboMimic, $(8,1)$ for VLAs in simulation following GR00T N1.7~\cite{nvidia2026gr00tn17}, and $(32,8)$ for WAMs following Fast-WAM~\cite{yuan2026fastwam}.
$N$ counts intervals in the denoising time grid.
Native traverses these intervals sequentially, whereas \method{} processes $N$ action chunks at $t_0,\ldots,t_{N-1}$ in parallel.
In \method{}, $N=8,5,4,10$ for FM policies, XR0, GR00T, and WAMs, respectively.
For VLAs and WAMs, $N$ matches the denoising step count in each official implementation.
NFE counts denoising-network forward passes per replanning step, with one batched pass counted as one.
\method{} has $\mathrm{NFE}=1$ after native initialization, whereas SFP updates once per executed action and has $\mathrm{NFE}=E$.

\begin{figure*}[!t]
\centering
\includegraphics[width=\textwidth]{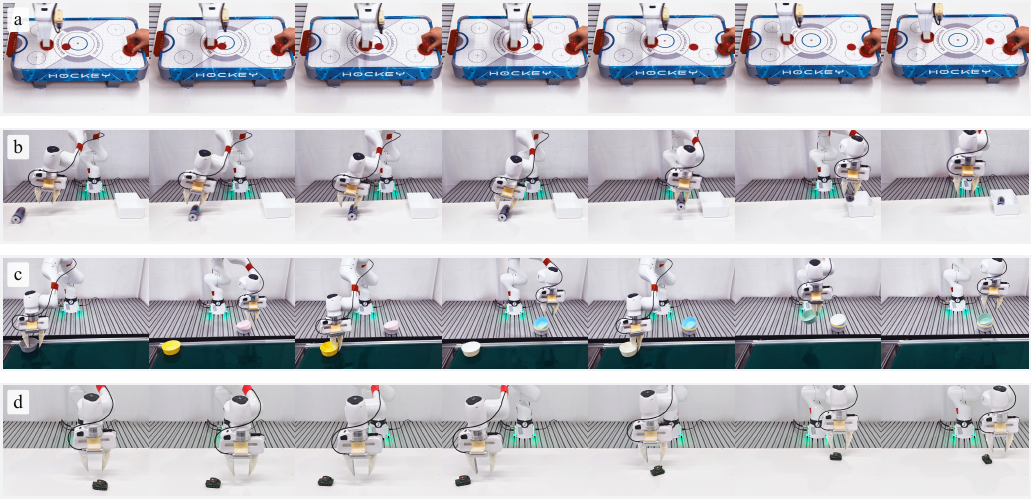}
\caption{\textbf{Dynamic real-world manipulation tasks.}
The robot (a) intercepts and returns incoming pucks,
(b) grasps a rolling bottle,
(c) collects and stacks six bowls from a moving conveyor, and
(d) follows a moving car to keep it visible in the wrist camera.
These tasks require timely responses to object motion. Frames are shown in chronological order from left to right.
Each method is evaluated for 50 episodes per task.
}
\label{fig:real_world_tasks}
\end{figure*}

\paragraph{Real-world evaluation.}
We evaluate GR00T N1.7 on four tasks in Figure~\ref{fig:real_world_tasks}, each with 100 demonstrations and 50 episodes per method.
Hockey scores the fraction of 10 pucks per episode returned toward their side of origin.
Rolling-bottle grasping requires grasping the moving bottle, and conveyor-belt stacking requires collecting and stacking all six bowls.
Car following scores the fraction of each 20\,s episode with the car visible in the wrist camera.

\paragraph{Evaluation metrics.}
We report mean simulation success rates and separately measure median action-generation latency after warmup on an A100 at batch size 1, from CPU-resident observations to decoded CPU actions.
Real-world model inference is timed on an RTX 4090.
Protocols and uncertainty estimates are provided in Sections~\ref{sec:supp_evaluation_protocols}--\ref{sec:supp_uncertainty}.

\subsection{Properties of \method{}}
\label{sec:main_results}

\paragraph{\method{} matches or exceeds multi-step task performance with one forward pass.}
Reusing intermediate states allows each forward pass to build on earlier refinement.
On RoboTwin~2.0, Fast-WAM reaches 91.0\% success with \method{}, compared with 89.4\% for ten-step Native and only 40.8\% for one-step Native, as shown in Table~\ref{tab:wam_results}.
In contrast, ParaSolver and ParaDiGMS refine each chunk independently and reach only 23.2\% on Google Robot VA with GR00T under the same one-pass budget, compared with 67.3\% for \method{} in Table~\ref{tab:vla_results}.

\begin{figure*}[!t]
\centering
\includegraphics[width=\textwidth,trim=0 6pt 0 2pt,clip]{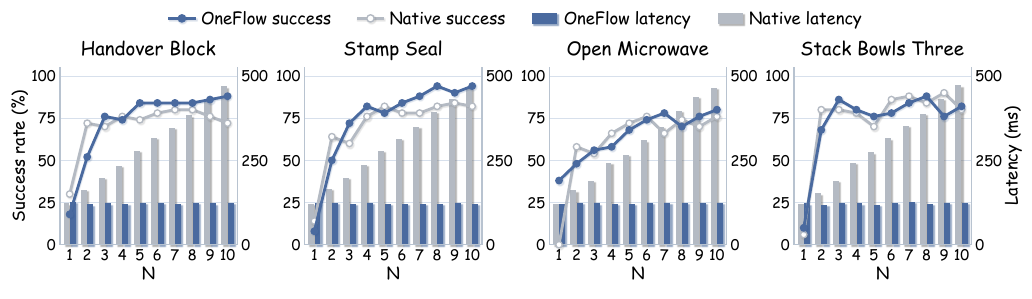}
\captionsetup{skip=4pt}
\caption{\textbf{Scaling test-time computation.}
Fast-WAM on four RoboTwin tasks at $H=32$, $E=8$, without engine acceleration.
Lines show success rates over 25 clean and 25 randomized scenes per configuration. Bars show median action-generation latency after warmup.}
\label{fig:fastwam_scaling}
\end{figure*}

\paragraph{\method{} scales test-time computation at nearly constant latency.}
Additional computation refines more intermediate action chunks in parallel without adding sequential forward passes.
As shown in Figure~\ref{fig:fastwam_scaling}, \method{} raises Fast-WAM success on Handover Block from 18\% to 88\% as $N$ grows from 1 to 10, while latency stays within 119.3--126.2\,ms.
Native also improves with more denoising steps, but sequential execution increases latency linearly.

\begin{figure}[!tb]
\centering
\includegraphics[width=\columnwidth]{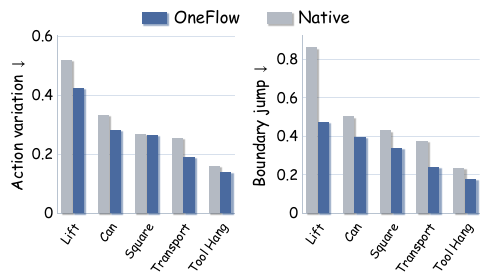}
\captionsetup{skip=4pt}
\caption{\textbf{Action smoothness and continuity on RoboMimic.}
For FM policies with state observations, we quantify smoothness in the left panel by action variation within executed chunks and continuity in the right panel by jumps at replanning boundaries.}
\label{fig:command_continuity}
\end{figure}

\paragraph{\method{} generalizes across flow-based robot policies.}
Without retraining, \method{} improves over multi-step Native for FM policies with state and RGB observations in Table~\ref{tab:mfp_results} and both WAMs under clean and randomized conditions in Table~\ref{tab:wam_results}, extending the benefit to joint video--action generation.
For VLAs in Table~\ref{tab:vla_results}, \method{} matches or exceeds multi-step Native on every Google Robot and WidowX setting.
XR0 improves on all four WidowX tasks, raising average success from 60.8\% to 78.6\%, and \methodplus{} reaches 73.4\%.
GR00T improves on VA and WidowX and matches Native on VM at 77.2\% versus 77.3\%.

\paragraph{\methodplus{} delivers up to 30$\times$ end-to-end action-generation speedups.}
On VLAs and WAMs, \method{} delivers a 1.9--4.9$\times$ end-to-end action-generation speedup over Native, and \methodplus{} raises this to 10.3--30.3$\times$, as shown in Table~\ref{tab:hardware_ablation}.
\methodplus{} reaches 9.77\,ms for GR00T and 16.62\,ms for Fast-WAM.
Even with the engine, ten-step Native takes 51.83\,ms for Fast-WAM, as shown in Table~\ref{tab:native_engine_latency}.

\paragraph{\method{} reduces action variation within chunks and jumps between chunks.}
For FM policies with state observations, we compare changes between consecutive translational actions against eight-step Native on five RoboMimic tasks with matched source noise.
As shown in Figure~\ref{fig:command_continuity}, \method{} reduces within-chunk action variation by 15.3\% and boundary jumps by 32.3\% relative to Native, with improvements on all five tasks.
The larger relative reduction at boundaries reflects reusing and refining~overlapping~chunks.

\paragraph{\methodplus{} enables responsive manipulation in dynamic real-world tasks.}
With GR00T N1.7, \methodplus{} outperforms Native and \method{} on all four real-world tasks in Table~\ref{tab:real_world_results}.
Hockey return rate rises from 6\% with Native to 66\% with \methodplus{}, while car-following rate rises from 12\% to 54\%, showing gains in both brief interception events and sustained target tracking.
Median model inference latency is 46.99\,ms for Native and 11.97\,ms for \methodplus{}.

\newsavebox{\realworldresultstable}
\begin{table}[!htbp]
\centering
\begingroup
\footnotesize
\setlength{\tabcolsep}{1.5pt}
\newlength{\realworldtaskwidth}
\settowidth{\realworldtaskwidth}{Conveyor $\uparrow$}
\resulttable
\sbox{\realworldresultstable}{%
\begin{tabular}{@{}l
                *{4}{S[table-format=2.0,round-precision=0,table-column-width=\realworldtaskwidth]}
                S[table-format=2.2,round-precision=2]}
\toprule
Method & {Hockey $\uparrow$} & {Bottle $\uparrow$} & {Conveyor $\uparrow$} & {Car $\uparrow$} & {Latency $\downarrow$} \\
\midrule
Native & 6 & 18 & 0 & 12 & 46.99 \\
\hdashline
\tablemethod{\method{}} & \cellcolor{secondresult} 34 & \cellcolor{secondresult} 44 & \cellcolor{secondresult} 22 & \cellcolor{secondresult} 24 & \cellcolor{secondresult} 27.98 \\
\tablemethod{\methodplus{}} & \cellcolor{bestresult} 66 & \cellcolor{bestresult} 72 & \cellcolor{bestresult} 30 & \cellcolor{bestresult} 54 & \cellcolor{bestresult} 11.97 \\
\bottomrule
\end{tabular}%
}
\begin{minipage}{\wd\realworldresultstable}
\captionsetup{width=\linewidth,skip=5pt,justification=justified,singlelinecheck=false}
\caption{\textbf{Real-world performance of GR00T N1.7.}
Rates (\%) measure puck returns (Hockey), success (Bottle and Conveyor), and tracking (Car).
Latency: median model inference time (RTX 4090, ms).
The \resultranklegend{} values are highlighted.}
\label{tab:real_world_results}
\usebox{\realworldresultstable}
\end{minipage}
\endgroup
\end{table}

\subsection{Ablations}
\label{sec:ablation}

\paragraph{Task performance.}
\method{} relies on the rolling pipeline for high success rates.
We ablate XR0 on Google Robot with one forward pass per replanning step, as shown in Table~\ref{tab:component_ablation}.
Retaining only source and endpoint states lowers VA success from 75.9\% to 29.0\%.
Reducing $N$ from 5 to 1 or disabling streaming alignment lowers VA success to 70.7\% and 62.2\%, respectively.
Without parallel reconstruction, only the output endpoint is updated, and success falls to 6.7\% on VM and 8.7\% on VA.
This decline shows that intermediate states must incorporate the latest observation so that subsequent replanning steps can build on the updated estimates.

\newsavebox{\componentablationtable}
\begin{table}[!htbp]
\centering
\begingroup
\small
\setlength{\tabcolsep}{2pt}
\resulttable
\newcommand{\componentablationcontents}{%
\begin{tabular}{l*{2}{S[table-format=2.1]S[table-format=-2.1]}}
\toprule
& \multicolumn{2}{c}{\textbf{VM}} & \multicolumn{2}{c}{\textbf{VA}} \\
\cmidrule(lr){2-3}\cmidrule(lr){4-5}
\multicolumn{1}{c}{\multirow{-2}{*}{Variant}} & {SR $\uparrow$} & {$\Delta$} & {SR $\uparrow$} & {$\Delta$} \\
\midrule
\rowcolor{ablationresult}
\method{} & 89.24382716049382716049382716049382716049 & 0 & 75.86988936988936988936988936988936988937 & 0 \\
\addlinespace[1.5pt]
w/o rolling pipeline & 42.21604938271604938271604938271604938272 & -47.02777777777777777777777777777777777777 & 28.95214045214045214045214045214045214045 & -46.91774891774891774891774891774891774892 \\
w/o parallel denoising & 84.5 & -4.7 & 70.7 & -5.1 \\
w/o streaming alignment & 84.13271604938271604938271604938271604938 & -5.11111111111111111111111111111111111111 & 62.24210357543690877024210357543690877024 & -13.62778579445246111912778579445246111913 \\
w/o parallel reconstruction & 6.65432098765432 &  -82.5895061728395 & 8.674442841109506 &  -67.19544652877984 \\
\bottomrule
\end{tabular}%
}
\sbox{\componentablationtable}{\componentablationcontents}
\addtolength{\tabcolsep}{\dimexpr(\columnwidth-\wd\componentablationtable)/10\relax}
\sbox{\componentablationtable}{\componentablationcontents}
\begin{minipage}{\wd\componentablationtable}
\captionsetup{width=\linewidth,skip=4pt,justification=justified,singlelinecheck=false}
\caption{\textbf{Component ablations of \method{}.}
Success rates (SR, \%) for Xiaomi Robotics 0 on Google Robot under VM and VA.
$\Delta$ denotes the difference from the full method.}
\label{tab:component_ablation}
\usebox{\componentablationtable}
\end{minipage}
\endgroup
\end{table}

\paragraph{Inference efficiency.}
For Fast-WAM, \method{} provides larger speedups over Native as $N$ increases.
Without engine acceleration, \method{} offers no speedup at $N=1$ across the four tasks in Figure~\ref{fig:fastwam_scaling}, but achieves a 1.28--1.36$\times$ end-to-end action-generation speedup at $N=2$ and 3.78--3.85$\times$ at $N=10$.
At larger $N$, one batched forward pass replaces more sequential Native forward passes.
In the cumulative ablations in Table~\ref{tab:hardware_ablation}, CUDA graphs yield the largest relative latency reduction for GR00T, from 57.95\,ms to 20.63\,ms, whereas operator fusion provides the largest for OpenWAM, from 38.60\,ms to 19.62\,ms.

\section{Conclusion}
\label{sec:conclusion}

In this paper, we showed that flow-based robot policies can retain multi-step generation quality at single-pass latency without retraining.
Rather than trading computation for speed, \method{} \emph{scales test-time computation within a single forward pass} by amortizing sequential denoising across continuous replanning steps.
Across flow-matching policies, VLAs, and WAMs, OneFlow simultaneously matches or exceeds multi-step task performance, maintains nearly constant latency as test-time computation increases, and improves action smoothness and boundary continuity.
Together with our system-level execution engine, \methodplus{} achieves up to 30$\times$ end-to-end speedups, empowering pretrained policies to handle highly dynamic real-world tasks such as playing hockey.
As robot foundation models continue to grow in scale and capability, \method{} provides a general and scalable path to deploy them at the timescale of physical interaction.

\makeatletter
\iftoggle{cvprfinal}{}{%
  \clearpage
  \global\@colroom\@colht
  \global\vsize\@colht
}
\makeatother
\section*{LLM Usage Statement}
We used OpenAI GPT models to assist with manuscript drafting and language editing, and OpenAI Codex to check submission requirements.
For the car-following evaluation, we used GPT 6.1 Terra to annotate car visibility in sampled wrist-camera frames.
We manually reviewed the complete videos and resolved uncertain labels and visibility transitions, as described in Section~\ref{sec:supp_real_world_protocols}.
The authors take full responsibility for all content and results.

{
    \small
    \finalhyphendemerits=1000000
    \hyphenation{systems}
    \bibliographystyle{ieeenat_fullname}
    \bibliography{main}

@article{pan2025noising,
  author = {Pan, Chaoyi and Anantharaman, Giri and Huang, Nai-Chieh and Jin, Claire and Pfrommer, Daniel and Yuan, Chenyang and Permenter, Frank and Qu, Guannan and Boffi, Nicholas and Shi, Guanya and Simchowitz, Max},
  title = {Much Ado About Noising: Dispelling the Myths of Generative Robotic Control},
  journal = {arXiv preprint arXiv:2512.01809},
  year = {2025},
  url = {https://arxiv.org/abs/2512.01809}
}

@inproceedings{mandlekar2022robomimic,
  author = {Mandlekar, Ajay and Xu, Danfei and Wong, Josiah and Nasiriany, Soroush and Wang, Chen and Kulkarni, Rohun and Fei-Fei, Li and Savarese, Silvio and Zhu, Yuke and Mart{\'i}n-Mart{\'i}n, Roberto},
  title = {What Matters in Learning from Offline Human Demonstrations for Robot Manipulation},
  booktitle = {Proceedings of the 5th Conference on Robot Learning},
  series = {Proceedings of Machine Learning Research},
  volume = {164},
  pages = {1678--1690},
  year = {2022},
  url = {https://proceedings.mlr.press/v164/mandlekar22a.html}
}

@article{li2024simpler,
  author = {Li, Xuanlin and Hsu, Kyle and Gu, Jiayuan and Pertsch, Karl and Mees, Oier and Walke, Homer Rich and Fu, Chuyuan and Lunawat, Ishikaa and Sieh, Isabel and Kirmani, Sean and Levine, Sergey and Wu, Jiajun and Finn, Chelsea and Su, Hao and Vuong, Quan and Xiao, Ted},
  title = {Evaluating Real-World Robot Manipulation Policies in Simulation},
  journal = {arXiv preprint arXiv:2405.05941},
  year = {2024},
  url = {https://arxiv.org/abs/2405.05941}
}

@article{chen2025robotwin,
  author = {Chen, Tianxing and Chen, Zanxin and Chen, Baijun and Cai, Zijian and Liu, Yibin and Li, Zixuan and Liang, Qiwei and Lin, Xianliang and Ge, Yiheng and Gu, Zhenyu and others},
  title = {{RoboTwin 2.0}: A Scalable Data Generator and Benchmark with Strong Domain Randomization for Robust Bimanual Robotic Manipulation},
  journal = {arXiv preprint arXiv:2506.18088},
  year = {2025},
  url = {https://arxiv.org/abs/2506.18088}
}

@inproceedings{lipman2023flowmatching,
  author = {Yaron Lipman and Ricky T. Q. Chen and Heli Ben-Hamu and Maximilian Nickel and Matt Le},
  title = {Flow Matching for Generative Modeling},
  booktitle = {International Conference on Learning Representations},
  year = {2023},
  url = {https://arxiv.org/abs/2210.02747}
}

@inproceedings{black2025pi0,
  author = {Kevin Black and Noah Brown and Danny Driess and Adnan Esmail and Michael Robert Equi and Chelsea Finn and Niccolo Fusai and Lachy Groom and Karol Hausman and Brian Ichter and Szymon Jakubczak and Tim Jones and Liyiming Ke and Sergey Levine and Adrian Li-Bell and Mohith Mothukuri and Suraj Nair and Karl Pertsch and Lucy Xiaoyang Shi and Laura Smith and James Tanner and Quan Vuong and Anna Walling and Haohuan Wang and Ury Zhilinsky},
  title = {{$\pi_0$}: A Vision-Language-Action Flow Model for General Robot Control},
  booktitle = {Proceedings of Robotics: Science and Systems},
  year = {2025},
  doi = {10.15607/RSS.2025.XXI.010},
  url = {https://www.roboticsproceedings.org/rss21/p010.html}
}

@inproceedings{shih2023parallel,
  author = {Andy Shih and Suneel Belkhale and Stefano Ermon and Dorsa Sadigh and Nima Anari},
  title = {Parallel Sampling of Diffusion Models},
  booktitle = {Advances in Neural Information Processing Systems},
  volume = {36},
  year = {2023},
  url = {https://proceedings.neurips.cc/paper_files/paper/2023/hash/0d1986a61e30e5fa408c81216a616e20-Abstract.html}
}

@inproceedings{black2025rtc,
  author = {Kevin Black and Manuel Y. Galliker and Sergey Levine},
  title = {Real-Time Execution of Action Chunking Flow Policies},
  booktitle = {Advances in Neural Information Processing Systems},
  volume = {38},
  year = {2025},
  url = {https://arxiv.org/abs/2506.07339}
}

@inproceedings{hu2024adaflow,
  author = {Hu, Xixi and Liu, Bo and Liu, Xingchao and Liu, Qiang},
  title = {{AdaFlow}: Imitation Learning with Variance-Adaptive Flow-Based Policies},
  booktitle = {Advances in Neural Information Processing Systems},
  volume = {37},
  doi = {10.52202/079017-4405},
  url = {https://papers.neurips.cc/paper_files/paper/2024/hash/fa9cfdb49f7de3dee54007f84c0745b1-Abstract-Conference.html},
  year = {2024}
}

@article{ye2026dreamzero,
  author = {Ye, Seonghyeon and Ge, Yunhao and Zheng, Kaiyuan and Gao, Shenyuan and Yu, Sihyun and Kurian, George and Indupuru, Suneel and Tan, You Liang and Zhu, Chuning and Xiang, Jiannan and Malik, Ayaan and Lee, Kyungmin and Liang, William and Ranawaka, Nadun and Gu, Jiasheng and Xu, Yinzhen and Wang, Guanzhi and Hu, Fengyuan and Narayan, Avnish and Bjorck, Johan and Wang, Jing and Kim, Gwanghyun and Niu, Dantong and Zheng, Ruijie and Xie, Yuqi and Wu, Jimmy and Wang, Qi and Julian, Ryan and Xu, Danfei and Du, Yilun and Chebotar, Yevgen and Reed, Scott and Kautz, Jan and Zhu, Yuke and Fan, Linxi "Jim" and Jang, Joel},
  title = {World Action Models are Zero-shot Policies},
  journal = {arXiv preprint arXiv:2602.15922},
  url = {https://arxiv.org/abs/2602.15922},
  year = {2026}
}

@article{fang2026probeflow,
  author = {Fang, Zhou and Wang, Jiaqi and Zhou, Yi and Shi, Qiongfeng},
  title = {{ProbeFlow}: Training-Free Adaptive Flow Matching for Vision-Language-Action Models},
  journal = {arXiv preprint arXiv:2603.17850},
  url = {https://arxiv.org/abs/2603.17850},
  year = {2026}
}

@inproceedings{yang2025efficientvla,
  author = {Yang, Yantai and Wang, Yuhao and Wen, Zichen and Zhongwei, Luo and Zou, Chang and Zhang, Zhipeng and Wen, Chuan and Zhang, Linfeng},
  title = {{EfficientVLA}: Training-Free Acceleration and Compression for Vision-Language-Action Models},
  booktitle = {Advances in Neural Information Processing Systems},
  volume = {38},
  doi = {10.52202/085713-1365},
  url = {https://proceedings.neurips.cc/paper_files/paper/2025/hash/3a2ef31a1e45908901adc0ca853a8faf-Abstract-Conference.html},
  year = {2025}
}

@inproceedings{prasad2024consistency,
  author = {Prasad, Aaditya and Lin, Kevin and Wu, Jimmy and Zhou, Linqi and Bohg, Jeannette},
  title = {Consistency Policy: Accelerated Visuomotor Policies via Consistency Distillation},
  booktitle = {Proceedings of Robotics: Science and Systems},
  doi = {10.15607/RSS.2024.XX.071},
  url = {https://www.roboticsproceedings.org/rss20/p071.html},
  year = {2024}
}

@article{oi2026actioncache,
  author = {Oi, Ryuji and Otsuka, Hikari and Matsushima, Kosuke and Ichikawa, Yuki and Motomura, Masato and Kaneko, Tatsuya and Fujiki, Daichi},
  title = {{ActionCache}: Training-Free Acceleration for Vision-Language-Action Models with Action Caching and Refinement},
  journal = {arXiv preprint arXiv:2607.06370},
  url = {https://arxiv.org/abs/2607.06370},
  year = {2026}
}

@article{park2026reactive,
  author = {Park, Sungjae and Tulsiani, Shubham},
  title = {{$\pi\mathbf{R}^2$: Reactive Real-time Flow Policies}},
  journal = {arXiv preprint arXiv:2607.26055},
  url = {https://arxiv.org/abs/2607.26055},
  year = {2026}
}

@inproceedings{tang2024parataa,
  author = {Tang, Zhiwei and Tang, Jiasheng and Luo, Hao and Wang, Fan and Chang, Tsung-Hui},
  title = {Accelerating Parallel Sampling of Diffusion Models},
  booktitle = {Proceedings of the 41st International Conference on Machine Learning},
  volume = {235},
  series = {Proceedings of Machine Learning Research},
  pages = {47800--47818},
  url = {https://proceedings.mlr.press/v235/tang24f.html},
  year = {2024}
}

@inproceedings{lu2025parasolver,
  author = {Lu, Jianrong and Zhu, Zhiyu and Hou, Junhui},
  title = {{ParaSolver}: A Hierarchical Parallel Integral Solver for Diffusion Models},
  booktitle = {International Conference on Learning Representations},
  url = {https://proceedings.iclr.cc/paper_files/paper/2025/hash/6733cf15e10e2cd1d59af033c3bb8507-Abstract-Conference.html},
  year = {2025}
}

@inproceedings{huang2026ropa,
  author = {Huang, Zile and Lim, Ser-Nam},
  title = {Robust Parallel Diffusion Sampling via Dynamic {Jacobian} Bandwidth},
  booktitle = {Proceedings of the 43rd International Conference on Machine Learning},
  volume = {306},
  series = {Proceedings of Machine Learning Research},
  pages = {47080--47100},
  url = {https://proceedings.mlr.press/v306/huang26ad.html},
  year = {2026}
}

@inproceedings{frans2025shortcut,
  author = {Frans, Kevin and Hafner, Danijar and Levine, Sergey and Abbeel, Pieter},
  title = {One Step Diffusion via Shortcut Models},
  booktitle = {International Conference on Learning Representations},
  url = {https://arxiv.org/abs/2410.12557},
  year = {2025}
}

@inproceedings{geng2025meanflows,
  author = {Geng, Zhengyang and Deng, Mingyang and Bai, Xingjian and Kolter, J. Zico and He, Kaiming},
  title = {Mean Flows for One-step Generative Modeling},
  booktitle = {Advances in Neural Information Processing Systems},
  url = {https://arxiv.org/abs/2505.13447},
  year = {2025}
}

@article{wang2024onedp,
  author = {Wang, Zhendong and Li, Zhaoshuo and Mandlekar, Ajay and Xu, Zhenjia and Fan, Jiaojiao and Narang, Yashraj and Fan, Linxi and Zhu, Yuke and Balaji, Yogesh and Zhou, Mingyuan and Liu, Ming-Yu and Zeng, Yu},
  title = {One-Step Diffusion Policy: Fast Visuomotor Policies via Diffusion Distillation},
  journal = {arXiv preprint arXiv:2410.21257},
  url = {https://arxiv.org/abs/2410.21257},
  year = {2024}
}

@article{chen2026letitbesimple,
  author = {Chen, Yitong and Zhang, Shiduo and Gong, Jingjing and Qiu, Xipeng},
  title = {Let It Be Simple: One-Step Action Generation for Vision-Language-Action Models},
  journal = {arXiv preprint arXiv:2606.05737},
  url = {https://arxiv.org/abs/2606.05737},
  year = {2026}
}

@article{hoeg2024streaming,
  author = {H{\o}eg, Sigmund H. and Du, Yilun and Egeland, Olav},
  title = {Streaming Diffusion Policy: Fast Policy Synthesis with Variable Noise Diffusion Models},
  journal = {arXiv preprint arXiv:2406.04806},
  url = {https://arxiv.org/abs/2406.04806},
  year = {2024}
}

@article{chen2025rnrdp,
  author = {Chen, Zhuoqun and Yuan, Xiu and Mu, Tongzhou and Su, Hao},
  title = {Responsive Noise-Relaying Diffusion Policy: Responsive and Efficient Visuomotor Control},
  journal = {arXiv preprint arXiv:2502.12724},
  url = {https://arxiv.org/abs/2502.12724},
  year = {2025}
}

@inproceedings{chen2024diffusionforcing,
  author = {Chen, Boyuan and Mons{\'o}, Diego Mart{\'i} and Du, Yilun and Simchowitz, Max and Tedrake, Russ and Sitzmann, Vincent},
  title = {Diffusion Forcing: Next-token Prediction Meets Full-Sequence Diffusion},
  booktitle = {Advances in Neural Information Processing Systems},
  url = {https://arxiv.org/abs/2407.01392},
  year = {2024}
}

@article{physicalintelligence2026pi07,
  author = {{Physical Intelligence} and Ai, Bo and Amin, Ali and Aniceto, Raichelle and Balakrishna, Ashwin and Balke, Greg and Black, Kevin and Bokinsky, George and Cao, Shihao and Charbonnier, Thomas and Choudhary, Vedant and Collins, Foster and Conley, Ken and Connors, Grace and Darpinian, James and Dhabalia, Karan and Dhaka, Maitrayee and DiCarlo, Jared and Driess, Danny and Equi, Michael and Esmail, Adnan and Fang, Yunhao and Finn, Chelsea and Glossop, Catherine and Godden, Thomas and Goryachev, Ivan and Groom, Lachlan and Habeeb, Haroun and Hancock, Hunter and Hausman, Karol and Hussein, Gashon and Hwang, Victor and Ichter, Brian and Jacobsen, Connor and Jakubczak, Szymon and Jen, Rowan and Jones, Tim and Kammerer, Gregg and Katz, Ben and Ke, Liyiming and Khadikov, Mairbek and Kuchi, Chandra and Lamb, Marinda and LeBlanc, Devin and LeCount, Brendon and Levine, Sergey and Li, Xinyu and Li-Bell, Adrian and Lialin, Vladislav and Liang, Zhonglin and Lim, Wallace and Lu, Yao and Luo, Enyu and Mano, Vishnu and Marwaha, Nandan and Mongush, Aikys and Murphy, Liam and Nair, Suraj and Patterson, Tyler and Pertsch, Karl and Ren, Allen Z. and Schelske, Gavin and Sharma, Charvi and Shi, Baifeng and Shi, Lucy Xiaoyang and Smith, Laura and Springenberg, Jost Tobias and Stachowicz, Kyle and Stoeckle, Will and Tang, Jiaming and Tanner, Jimmy and Tekeste, Shalom and Torne, Marcel and Vedder, Kyle and Vuong, Quan and Walling, Anna and Wang, Haohuan and Wang, Jason and Wang, XuDong and Whalen, Chris and Whitmore, Samuel and Williams, Blake and Xu, Charles and Yoo, Sukwon and Yu, Lili and Zhang, Wuming and Zhang, Zhuoyang and Zhilinsky, Ury},
  title = {{${\pi}_{0.7}$: a Steerable Generalist Robotic Foundation Model with Emergent Capabilities}},
  journal = {arXiv preprint arXiv:2604.15483},
  year = {2026},
  url = {https://arxiv.org/abs/2604.15483}
}

@article{wang2026openwam,
  author = {Wang, Yuran and Huang, Siqiao and Li, Mingleyang and Zhang, Chenhao and Liang, Jiaqi and Jin, Weiyang and Chen, Yue and Chi, Xuemin and Zhou, Donghao and Yu, Qize and Wang, Yu-Kai and Rui, Yuhan and Yao, Shenzhe and Yuan, Zhen and Shen, Zhenhao and Zhu, Kefei and Zhu, Zijie and Gao, Ning and Chi, Xiaowei and He, Guanqi and Zhang, Shanghang and Dong, Hao and Shao, Lin and Zhao, Hang},
  title = {{OpenWAM: An Open, Modular Exploration Towards Systematic World-Action Model Pretraining}},
  journal = {arXiv preprint arXiv:2609.07398},
  year = {2026},
  url = {https://arxiv.org/abs/2609.07398}
}

@article{yuan2026fastwam,
  author = {Yuan, Tianyuan and Dong, Zibin and Liu, Yicheng and Zhao, Hang},
  title = {{Fast-WAM: Do World Action Models Need Test-time Future Imagination?}},
  journal = {arXiv preprint arXiv:2603.16666},
  year = {2026},
  url = {https://arxiv.org/abs/2603.16666}
}

@article{cai2026xiaomi,
  author = {Cai, Rui and Guo, Jun and He, Xinze and Jin, Piaopiao and Li, Jie and Lin, Bingxuan and Liu, Futeng and Liu, Wei and Ma, Fei and Ma, Kun and Qiu, Feng and Qu, Heng and Su, Yifei and Sun, Qiao and Wang, Dong and Wang, Donghao and Wang, Yunhong and Wu, Rujie and Xiang, Diyun and Yang, Yu and Ye, Hangjun and Zhang, Yuan and Zhou, Quanyun},
  title = {{Xiaomi-Robotics-0: An Open-Sourced Vision-Language-Action Model with Real-Time Execution}},
  journal = {arXiv preprint arXiv:2602.12684},
  year = {2026},
  url = {https://arxiv.org/abs/2602.12684}
}

@article{jiang2025streamingflow,
  author = {Jiang, Sunshine and Fang, Xiaolin and Roy, Nicholas and Lozano-P{\'e}rez, Tom{\'a}s and Kaelbling, Leslie Pack and Ancha, Siddharth},
  title = {{Streaming Flow Policy: Simplifying diffusion/flow-matching policies by treating action trajectories as flow trajectories}},
  journal = {arXiv preprint arXiv:2505.21851},
  year = {2025},
  url = {https://arxiv.org/abs/2505.21851}
}

@article{jia2026a2a,
  author = {Jia, Jindou and Li, Gen and Chen, Xiangyu and An, Tuo and Hu, Yuxuan and Li, Jingliang and Guo, Xinying and Yang, Jianfei},
  title = {{Action-to-Action Flow Matching}},
  journal = {arXiv preprint arXiv:2602.07322},
  year = {2026},
  url = {https://arxiv.org/abs/2602.07322}
}

@article{duan2025rtidp,
  author = {Duan, Yufei and Yin, Hang and Kragic, Danica},
  title = {{Real-Time Iteration Scheme for Diffusion Policy}},
  journal = {arXiv preprint arXiv:2508.05396},
  year = {2025},
  url = {https://arxiv.org/abs/2508.05396}
}

@article{jiang2026ssip,
  author = {Jiang, Puming and Wang, Meiyi and Lin, Kelvin and Hao, Ce and Soh, Harold},
  title = {{Guided Streaming Stochastic Interpolant Policy}},
  journal = {arXiv preprint arXiv:2605.10051},
  year = {2026},
  url = {https://arxiv.org/abs/2605.10051}
}

@article{shao2026driftingheads,
  author = {Shao, Xihe},
  title = {{Technical Report: One-Step Drifting Action Heads for GR00T N1.7}},
  journal = {arXiv preprint arXiv:2609.18108},
  year = {2026},
  url = {https://arxiv.org/abs/2609.18108}
}

@article{yu2026paraanya,
  author = {Yu, Chee-En and Tan, Xiao-Xi and Lin, Yi-Cheng and Tsai, Yun-Shao and Yu, Chee-An and Lee, Hung-yi},
  title = {{ParaAnya: Accelerating Parallel Diffusion Sampling with Plug-and-Play Output Caching}},
  journal = {arXiv preprint arXiv:2609.36522},
  year = {2026},
  url = {https://arxiv.org/abs/2609.36522}
}

@article{lu2026faster,
  author = {Lu, Yuxiang and Liu, Zhe and Fan, Xianzhe and Yang, Zhenya and Hou, Jinghua and Li, Junyi and Ding, Kaixin and Zhao, Hengshuang},
  title = {{FASTER: Rethinking Real-Time Flow VLAs}},
  journal = {arXiv preprint arXiv:2603.19199},
  year = {2026},
  url = {https://arxiv.org/abs/2603.19199}
}

@article{shi2026streamingvla,
  author = {Shi, Yiran and Guo, Dongqi and Zhao, Tianchen and Gao, Feng and Shi, Liangzhi and Yu, Chao and Mo, ZhiJian and Xiao, Qihua and Peng, XiaoShuai and Liao, Qingmin and Wang, Yu},
  title = {{StreamingVLA: Streaming Vision-Language-Action Model with Action Flow Matching and Adaptive Early Observation}},
  journal = {arXiv preprint arXiv:2603.28565},
  year = {2026},
  url = {https://arxiv.org/abs/2603.28565}
}

@article{zhou2026ucaflow,
  author = {Zhou, Xinyu and Cai, Zikun and Zuo, Kuangji and Li, Gen and Ma, Boyu and Lu, Yanshuo and Song, Yutong and Yuan, Mingqi and Chen, Jiayu and Yang, Jianfei},
  title = {{Unified Condition-Action Modeling for Accurate One-Step Action Generation}},
  journal = {arXiv preprint arXiv:2608.16153},
  year = {2026},
  url = {https://arxiv.org/abs/2608.16153}
}

@inproceedings{chi2023diffusionpolicy,
  author = {Cheng Chi and Siyuan Feng and Yilun Du and Zhenjia Xu and Eric Cousineau and Benjamin Burchfiel and Shuran Song},
  title = {Diffusion Policy: Visuomotor Policy Learning via Action Diffusion},
  booktitle = {Proceedings of Robotics: Science and Systems},
  year = {2023},
  doi = {10.15607/RSS.2023.XIX.026},
  url = {https://roboticsproceedings.org/rss19/p026.pdf}
}

@misc{nvidia2026gr00tn17,
  author = {{NVIDIA}},
  title = {{GR00T N1.7 3B Model Card}},
  year = {2026},
  howpublished = {Hugging Face},
  url = {https://huggingface.co/nvidia/GR00T-N1.7-3B},
  note = {Accessed October 11, 2026}
}

@article{ding2025rfmp,
  author = {Ding, Haoran and Jaquier, No{\'e}mie and Peters, Jan and Rozo, Leonel},
  title = {{Fast and Robust Visuomotor Riemannian Flow Matching Policy}},
  journal = {IEEE Transactions on Robotics},
  volume = {41},
  pages = {5327--5343},
  year = {2025},
  doi = {10.1109/TRO.2025.3601293},
  url = {https://arxiv.org/abs/2412.10855}
}

@inproceedings{zhang2025flowpolicy,
  author = {Zhang, Qinglun and Liu, Zhen and Fan, Haoqiang and Liu, Guanghui and Zeng, Bing and Liu, Shuaicheng},
  title = {{FlowPolicy: Enabling Fast and Robust 3D Flow-based Policy via Consistency Flow Matching for Robot Manipulation}},
  booktitle = {Proceedings of the AAAI Conference on Artificial Intelligence},
  volume = {39},
  number = {14},
  pages = {14754--14762},
  year = {2025},
  doi = {10.1609/aaai.v39i14.33617},
  url = {https://arxiv.org/abs/2412.04987}
}

@inproceedings{yan2025maniflow,
  author = {Yan, Ge and Zhu, Jiyue and Deng, Yuquan and Yang, Shiqi and Qiu, Ri-Zhao and Cheng, Xuxin and Memmel, Marius and Krishna, Ranjay and Goyal, Ankit and Wang, Xiaolong and Fox, Dieter},
  title = {{ManiFlow: A General Robot Manipulation Policy via Consistency Flow Training}},
  booktitle = {Proceedings of The 9th Conference on Robot Learning},
  volume = {305},
  series = {Proceedings of Machine Learning Research},
  pages = {2268--2293},
  year = {2025},
  url = {https://proceedings.mlr.press/v305/yan25a.html}
}

@article{nvidia2025gr00t,
  author = {{NVIDIA} and Bjorck, Johan and Casta{\~n}eda, Fernando and Cherniadev, Nikita and Da, Xingye and Ding, Runyu and Fan, Linxi "Jim" and Fang, Yu and Fox, Dieter and Hu, Fengyuan and Huang, Spencer and Jang, Joel and Jiang, Zhenyu and Kautz, Jan and Kundalia, Kaushil and Lao, Lawrence and Li, Zhiqi and Lin, Zongyu and Lin, Kevin and Liu, Guilin and Llontop, Edith and Magne, Loic and Mandlekar, Ajay and Narayan, Avnish and Nasiriany, Soroush and Reed, Scott and Tan, You Liang and Wang, Guanzhi and Wang, Zu and Wang, Jing and Wang, Qi and Xiang, Jiannan and Xie, Yuqi and Xu, Yinzhen and Xu, Zhenjia and Ye, Seonghyeon and Yu, Zhiding and Zhang, Ao and Zhang, Hao and Zhao, Yizhou and Zheng, Ruijie and Zhu, Yuke},
  title = {{GR00T N1: An Open Foundation Model for Generalist Humanoid Robots}},
  journal = {arXiv preprint arXiv:2503.14734},
  year = {2025},
  url = {https://arxiv.org/abs/2503.14734}
}

@article{shukor2025smolvla,
  author = {Shukor, Mustafa and Aubakirova, Dana and Capuano, Francesco and Kooijmans, Pepijn and Palma, Steven and Zouitine, Adil and Aractingi, Michel and Pascal, Caroline and Russi, Martino and Marafioti, Andres and Alibert, Simon and Cord, Matthieu and Wolf, Thomas and Cadene, Remi},
  title = {{SmolVLA: A Vision-Language-Action Model for Affordable and Efficient Robotics}},
  journal = {arXiv preprint arXiv:2506.01844},
  year = {2025},
  url = {https://arxiv.org/abs/2506.01844}
}

@article{reuss2025flower,
  author = {Reuss, Moritz and Zhou, Hongyi and R{\"u}hle, Marcel and Ya{\u{g}}murlu, {\"O}mer Erdin{\c{c}} and Otto, Fabian and Lioutikov, Rudolf},
  title = {{FLOWER: Democratizing Generalist Robot Policies with Efficient Vision-Language-Action Flow Policies}},
  journal = {arXiv preprint arXiv:2509.04996},
  year = {2025},
  url = {https://arxiv.org/abs/2509.04996}
}

@article{zheng2025xvla,
  author = {Zheng, Jinliang and Li, Jianxiong and Wang, Zhihao and Liu, Dongxiu and Kang, Xirui and Feng, Yuchun and Zheng, Yinan and Zou, Jiayin and Chen, Yilun and Zeng, Jia and Zhang, Ya-Qin and Pang, Jiangmiao and Liu, Jingjing and Wang, Tai and Zhan, Xianyuan},
  title = {{X-VLA: Soft-Prompted Transformer as Scalable Cross-Embodiment Vision-Language-Action Model}},
  journal = {arXiv preprint arXiv:2510.10274},
  year = {2025},
  url = {https://arxiv.org/abs/2510.10274}
}

@article{bukhari2026rmfp,
  author = {Bukhari, S. Talha and Garrett, Austin and Wei, Yi and Ni, Ruiqi and Kingston, Zachary and Bera, Aniket},
  title = {{Faster Visuomotor Policy Learning on Action Manifolds via Riemannian MeanFlow}},
  journal = {arXiv preprint arXiv:2609.30127},
  year = {2026},
  url = {https://arxiv.org/abs/2609.30127}
}

@inproceedings{ji2026bac,
  author = {Ji, Kangye and Meng, Yuan and Cui, Hanyun and Li, Ye and Zhou, Jianbo and Hua, Shengjia and Chen, Lei and Wang, Zhi},
  title = {{Block-wise Adaptive Caching for Accelerating Diffusion Policy}},
  booktitle = {International Conference on Learning Representations},
  year = {2026},
  url = {https://arxiv.org/abs/2506.13456}
}

@inproceedings{ji2026sparseactiongen,
  author = {Ji, Kangye and Zhou, Jianbo and Meng, Yuan and Li, Ye and Cui, Hanyun and Wang, Zhi},
  title = {{Sparse ActionGen: Accelerating Diffusion Policy with Real-time Pruning}},
  booktitle = {Proceedings of the 43rd International Conference on Machine Learning},
  volume = {306},
  series = {Proceedings of Machine Learning Research},
  pages = {51692--51711},
  year = {2026},
  url = {https://proceedings.mlr.press/v306/ji26o.html}
}

@inproceedings{ji2026testtimesparsity,
  author = {Ji, Kangye and Meng, Yuan and Zhou, Jianbo and Li, Ye and Tang, Chen and Wang, Zhi},
  title = {{Test-time Sparsity for Extreme Fast Action Diffusion}},
  booktitle = {Proceedings of the IEEE/CVF Conference on Computer Vision and Pattern Recognition},
  pages = {9414--9423},
  year = {2026},
  url = {https://openaccess.thecvf.com/content/CVPR2026/html/Ji_Test-time_Sparsity_for_Extreme_Fast_Action_Diffusion_CVPR_2026_paper.html}
}

@article{xiong2026react,
  author = {Xiong, Houlong and Qiu, Zhenqi and Wang, Zechen and Zhang, Suohang and Ren, Yiyu and Xu, Wanting and Niu, Hongfei and He, Chengyang and Sun, Ge and Cheng, Ran and Zhu, Qian},
  title = {{REACT: Rolling Denoising and Dual Decoupling for Reactive Robot Control with VLA Models}},
  journal = {arXiv preprint arXiv:2610.12007},
  year = {2026},
  url = {https://arxiv.org/abs/2610.12007}
}

@article{li2026ofp,
  author = {Li, Shaolong and Sun, Lichao and Chen, Yongchao},
  title = {{One-Step Flow Policy: Self-Distillation for Fast Visuomotor Policies}},
  journal = {arXiv preprint arXiv:2603.12480},
  year = {2026},
  url = {https://arxiv.org/abs/2603.12480}
}

@article{wang2026evo,
  author = {Wang, Siying and Ji, Kangye and Wang, Di and Cheng, Fei},
  title = {{Evolving Cache Schedules for Fast Diffusion Policy Inference}},
  journal = {arXiv preprint arXiv:2607.20293},
  year = {2026},
  url = {https://arxiv.org/abs/2607.20293}
}

@article{liu2026realtimewam,
  author = {Liu, Huanan and Li, Ye and Ji, Kangye and Chen, Xiaoyu and Cui, Hanyun and Shen, Yutian and Meng, Yuan and Wu, Chenglei and Jiang, Jingyan and Li, Bo and Wang, Zhi},
  title = {{RealtimeWAM: How Fast Can I Run My World Action Model?}},
  journal = {arXiv preprint arXiv:2610.10079},
  year = {2026},
  url = {https://arxiv.org/abs/2610.10079}
}

@article{yuan2026qwenrobotmanip,
  author = {Yuan, Haoqi and Liang, Zhixuan and Chen, Anzhe and Wang, Ye and Li, Haoyang and Lin, Pei and Huang, Yiyang and Lei, Zixing and Zhang, Tong and Zhang, Jiazhao and Zhang, Jie and Fan, Jingyang and Zhou, Gengze and Peng, Qihang and Lv, Chenxu and Chen, Xiaoyue and Yang, An and Huang, Fei and Lin, Junyang and Liu, Dayiheng and Zhou, Jingren and Wu, Chenfei and Chen, Xiong-Hui},
  title = {{Qwen-RobotManip} Technical Report: Alignment Unlocks Scale for Robotic Manipulation Foundation Models},
  journal = {arXiv preprint arXiv:2606.17846},
  year = {2026},
  url = {https://arxiv.org/abs/2606.17846}
}

@article{liu2026agenticwam,
  author = {Liu, Zhuoyang and Niu, Dantong and Zhang, Botong and Shao, Boning and Wang, Jing and Zheng, Ruijie and Sharma, Yuvan and Lu, Runyu and Liu, Jiaming and Zhang, Renrui and Herzig, Roei and Bai, Yutong and Goldberg, Ken and Xu, Danfei and Zhu, Yuke and Wang, Guanzhi and Fan, Linxi {``Jim''} and Darrell, Trevor},
  title = {Agentic World Action Models},
  journal = {arXiv preprint arXiv:2610.30136},
  year = {2026},
  url = {https://arxiv.org/abs/2610.30136}
}

@article{an2026tops,
  author = {An, Tuo and Zhou, Chuhao and Dong, Jiahua and Li, Jingliang and Bai, Jiaqi and Jia, Jindou and Yang, Jianfei},
  title = {{TOPS}: Reshaping Flow Source and Transport for Multi-Task Robot Manipulation},
  journal = {arXiv preprint arXiv:2610.36694},
  year = {2026},
  url = {https://arxiv.org/abs/2610.36694}
}

@article{fang2026molmoact2,
  author = {Fang, Haoquan and Duan, Jiafei and Clay, Donovan and Wang, Sam and Liu, Shuo and Huang, Weikai and Fan, Xiang and Tsai, Wei-Chuan and Chen, Shirui and Wang, Yi Ru and Xing, Shanli and Cho, Jaemin and Park, Jae Sung and Eftekhar, Ainaz and Sushko, Peter and Farley, Karen and Wadhwa, Angad and Harrison, Cole and Han, Winson and Lee, Ying-Chun and VanderBilt, Eli and Hendrix, Rose and Ellawela, Suveen and Ngoo, Lucas and Chai, Joyce and Ren, Zhongzheng and Farhadi, Ali and Fox, Dieter and Krishna, Ranjay},
  title = {{MolmoAct2}: Action Reasoning Models for Real-World Deployment},
  journal = {arXiv preprint arXiv:2605.02881},
  year = {2026},
  url = {https://arxiv.org/abs/2605.02881}
}

@article{guo2026xwam,
  author = {Guo, Jun and Li, Qiwei and Li, Peiyan and Chen, Zilong and Sun, Nan and Su, Yifei and Wang, Heyun and Zhang, Yuan and Li, Xinghang and Liu, Huaping},
  title = {Unified {4D} World Action Modeling from Video Priors with Asynchronous Denoising},
  journal = {arXiv preprint arXiv:2604.26694},
  year = {2026},
  url = {https://arxiv.org/abs/2604.26694}
}

@article{sajnani2026uniwalm,
  author = {Sajnani, Rahul and Romeres, Diego and Zhang, Mingyuan and Gao, Kai and Qi, Carl and Huang, Baichuan and Sridhar, Srinath and Randle, Dylan and Ratliff, Lillian J. and Barreiros, Jose and Nambi, Manikantan and Vanbaar, Jeroen},
  title = {{UniWALM}: Unified World Action Language Model for Embodied Robot Control},
  journal = {arXiv preprint arXiv:2610.28626},
  year = {2026},
  url = {https://arxiv.org/abs/2610.28626}
}

@article{han2026adavla,
  author = {Han, Sunghwan and Han, Youngtae and Yi, Youngmin},
  title = {{AdaVLA}: Adaptive Step Flow Matching for Training-Free Acceleration of Vision-Language-Action Models},
  journal = {arXiv preprint arXiv:2608.29208},
  year = {2026},
  url = {https://arxiv.org/abs/2608.29208}
}

@article{li2026tvcache,
  author = {Li, Qianer and Zhang, Chengjie and Chen, Jingwen and Tong, Zanjia and Zhang, Jiyuan and Zhang, Hong},
  title = {Text-Vision Synergistic Token Caching: A Training-Free Framework for Efficient Vision-Language-Action Inference},
  journal = {arXiv preprint arXiv:2609.34319},
  year = {2026},
  url = {https://arxiv.org/abs/2609.34319}
}

@article{zuo2026deltaflow,
  author = {Zuo, Kuangji and An, Tuo and Guo, Xinying and Li, Gen and Zhao, Mengfei and Bai, Jiaqi and Lyu, Bofan and Yu, Zhuoyuan and Yang, Jinghan and Li, Jiayi and Jia, Jindou and Yang, Jianfei},
  title = {{$\Delta$} Flow Matching for Robot Foundation Models},
  journal = {arXiv preprint arXiv:2610.15794},
  year = {2026},
  url = {https://arxiv.org/abs/2610.15794}
}

@article{sujit2026onestep,
  author = {Sujit, Shivakanth and Nunziante, Luca and Dossa, Rousslan Fernand Julien and Arulkumaran, Kai},
  title = {When One Step Is Enough: An Empirical Study of {Euler} Integration in Flow-Matching Policies},
  journal = {arXiv preprint arXiv:2610.30735},
  year = {2026},
  url = {https://arxiv.org/abs/2610.30735}
}

@article{zhou2026rollingwam,
  author = {Zhou, Yinghua and Ye, Junjie and Zhao, Yiqi and Dong, Hao and Wang, Celina Shiyu and Ge, Ruohai and Yang, Tingyi and {Van Hoorick}, Basile and Sukhatme, Gaurav and Guizilini, Vitor and Wang, Yue},
  title = {{Rolling-WAM}: World Action Models with Rolling Imagination},
  journal = {arXiv preprint arXiv:2609.30247},
  year = {2026},
  url = {https://arxiv.org/abs/2609.30247}
}

@inproceedings{chen2024parallelblocks,
  author = {Chen, Haoxuan and Ren, Yinuo and Ying, Lexing and Rotskoff, Grant M.},
  title = {Accelerating Diffusion Models with Parallel Sampling: Inference at Sub-Linear Time Complexity},
  booktitle = {Advances in Neural Information Processing Systems},
  volume = {37},
  doi = {10.52202/079017-4248},
  year = {2024},
  url = {https://proceedings.neurips.cc/paper_files/paper/2024/hash/f162fa05675e3db4a733aafc081653cf-Abstract-Conference.html}
}
}

\appendix
\clearpage
\maketitlesupplementary

\renewcommand{\yanze}[1]{#1}

\makeatletter
\@ifundefined{c@oneflowalg}{\newcounter{oneflowalg}}{}
\makeatother

\setcounter{dbltopnumber}{3}
\renewcommand{\dbltopfraction}{0.95}
\renewcommand{\textfraction}{0.05}
\setlength{\intextsep}{6pt plus 1pt minus 1pt}
\setlength{\textfloatsep}{6pt plus 2pt minus 2pt}
\setlength{\dbltextfloatsep}{6pt plus 2pt minus 2pt}
\setlength{\abovedisplayskip}{6pt plus 2pt minus 2pt}
\setlength{\belowdisplayskip}{6pt plus 2pt minus 2pt}
\setlength{\belowdisplayshortskip}{3pt plus 2pt minus 2pt}
\let\suppresulttable\resulttable
\renewcommand{\resulttable}{%
  \suppresulttable
  \renewcommand{\arraystretch}{1.15}%
  \setlength{\heavyrulewidth}{0.6pt}%
  \setlength{\lightrulewidth}{0.32pt}%
  \captionsetup{skip=6.5pt,justification=raggedright,singlelinecheck=false}}
\renewcommand{\modelgroup}[2]{%
  \multicolumn{#1}{c}{\bfseries #2}\\
  \addlinespace[1pt]}
\raggedbottom
\makeatletter
\renewcommand\paragraph{\@startsection{paragraph}{4}{\z@}%
  {3.5pt plus 1pt}{-0.8em}{\normalfont\normalsize\bfseries}}
\makeatother

\noindent This supplement provides implementation details, experimental protocols, additional results, and limitations supporting the main paper.
Section~\ref{sec:supp_implementation} covers policy integration, closed-loop pseudocode, and properties of parallel reconstruction, followed by experimental protocols in Section~\ref{sec:supp_protocols}, additional results in Section~\ref{sec:supp_results}, and limitations in Section~\ref{sec:supp_limitations}.

\section{Implementation Details}
\label{sec:supp_implementation}

\subsection{Policy Integration and Algorithm}
\label{sec:supp_policy_interfaces}

\paragraph{Denoising schedules.}
\method{} operates directly on the native time parameterization, masks, and velocity convention of each pretrained policy without modifying architectures or weights.
FM policies, Xiaomi Robotics 0, and GR00T N1.7 integrate in ascending time $t_i\in[0,1]$ with remaining time $r_i=1-t_i$.
Fast-WAM and OpenWAM instead step along a descending noise schedule $\sigma_0>\sigma_1>\cdots>\sigma_N=0$ via
\[
    X_{i+1}=X_i-(\sigma_i-\sigma_{i+1})v_\theta.
\]
Under this descending schedule, streaming alignment in Eqs.~\ref{eq:tail_residual}--\ref{eq:streaming_alignment} replaces $r_i$ with the normalized scale $\sigma_i/\sigma_0$, reconstruction uses $\alpha_i=\sigma_{i+1}/\sigma_i$, and endpoint prediction in Eq.~\ref{eq:endpoint_prediction} becomes $D_i=C_i-\sigma_i V_i$.

\paragraph{Action padding.}
Several pretrained policies pack active actions into larger padded tensors, such as $8\times 32$ in Xiaomi Robotics 0, $40\times 132$ in GR00T N1.7, and $32\times 20$ in OpenWAM.
Streaming alignment shifts and extends only the active horizon $H$ and active dimensions, leaving padded entries untouched.

\paragraph{Visual conditioning in WAMs.}
Both Fast-WAM and OpenWAM are evaluated with their official checkpoints under identical current-frame visual conditioning for Native and \method{}.
Fast-WAM adopts video co-training without test-time future video imagination~\cite{yuan2026fastwam}, while OpenWAM runs in its isolated deployment mode conditioned on the current frame~\cite{wang2026openwam}.
In both cases, the joint video and action backbone encodes the current frame into attention key and value states once per replanning step.
The action head then reuses these shared visual states across all $N$ parallel chunks, matching the native inference path of each checkpoint without disabling any baseline video generation.

\paragraph{Closed-loop algorithm.}
Algorithm~\ref{alg:oneflow} details closed-loop execution with \method{}.
After sequential initialization at reset, each replanning step aligns retained chunks to the new horizon, evaluates $v_\theta$ on all $N$ candidates in one batched pass, and reconstructs the updated chunks via one matrix product as in Section~\ref{sec:parallel_reconstruction}.

\definecolor{algnavy}{HTML}{294F88}
\definecolor{algkw}{HTML}{3B5E94}
\definecolor{algcomment}{HTML}{5E718D}
\definecolor{algguide}{HTML}{C6D5E8}
\definecolor{alglinenum}{HTML}{8A96A8}
\definecolor{algrule}{HTML}{3B5E94}

\begin{figure}[!t]
\refstepcounter{oneflowalg}\label{alg:oneflow}
\begingroup
\small
\setlength{\parindent}{0pt}
\setlength{\fboxsep}{0pt}
\newcommand{\algbar}{\textcolor{algguide}{\rule[-3.8pt]{0.8pt}{12.4pt}}\hspace{0.65em}}
\newcommand{\algrow}[4][\mbox]{%
  \par\noindent%
  #1{\parbox{\columnwidth}{%
    \noindent\strut%
    \hspace*{2pt}\makebox[1.3em][r]{\scriptsize\textcolor{alglinenum}{#2}}\hspace{0.55em}%
    #3#4\hspace*{3.5pt}}}\par\vspace{1.2pt}}
\newcommand{\algtag}[1]{\hfill{\footnotesize\textcolor{algcomment}{#1}}}
\newcommand{\kw}[1]{\textbf{\textcolor{algkw}{#1}}}
{\color{algnavy}\hrule height 0.9pt}
\colorbox{headershade}{%
  \parbox{\columnwidth}{%
    \vspace{4.2pt}\noindent\hspace*{4pt}%
    \parbox{\dimexpr\columnwidth-8pt\relax}{%
      \textcolor{algnavy}{\textbf{Algorithm~\theoneflowalg.}}\hspace{0.32em}\textbf{Closed-Loop Action Generation with \method{}}}%
    \vspace{4.2pt}}}
{\color{algguide}\hrule height 0.5pt}
\vspace{4.5pt}
{\footnotesize
\noindent\hspace*{4pt}\parbox{\dimexpr\columnwidth-8pt\relax}{%
  \setlength{\baselineskip}{10.6pt}%
  \textcolor{algnavy}{\textbf{Inputs:}} Pretrained velocity network $v_\theta$, horizons $1\leq E<H$, grid $0=t_0<\cdots<t_N=1$ with $h_i=t_{i+1}-t_i$ and $r_i=1-t_i$.\\[3pt]
  \textcolor{algnavy}{\textbf{Precompute:}} Weights $\alpha_i=r_{i+1}/r_i$, source weights $b_i=r_i$, and lower-triangular matrix $\mathcal{M}\in\mathbb{R}^{N\times N}$ via Eq.~\ref{eq:convex_reconstruction}.}}
\vspace{4.5pt}
{\color{algguide}\hrule height 0.4pt}
\vspace{4pt}
\algrow{1}{}{\kw{for} replanning step $k=0,1,2,\ldots$ \kw{do}}
\algrow{2}{\algbar}{Receive latest observation $o_k$}
\algrow{3}{\algbar}{\kw{if} $k=0$ \kw{then}\algtag{\textit{$\triangleright$ Native initialization}}}
\algrow{4}{\algbar\algbar}{Draw $X_0^{0}\sim p_{\mathrm{src}}$}
\algrow{5}{\algbar\algbar}{\kw{for} $i=0,\ldots,N-1$ \kw{do}}
\algrow{6}{\algbar\algbar\algbar}{$X_{i+1}^{0}\leftarrow X_i^{0}+h_i v_\theta(X_i^{0},t_i,o_0)$\algtag{Eq.~\ref{eq:sequential_sampling}}}
\algrow{7}{\algbar}{\kw{else}\algtag{\textit{$\triangleright$ Rolling pipeline}}}
\algrow{}{\algbar\algbar}{{\footnotesize\textcolor{algkw}{\textit{$\triangleright$ Streaming alignment}}}}
\algrow{8}{\algbar\algbar}{Sample tail noise $\epsilon_k\in\mathbb{R}^{E\times d}$ from $p_{\mathrm{src}}$}
\algrow{9}{\algbar\algbar}{$C_0^{k}\leftarrow X_0^{k-1}[E:H]\mathbin{\Vert}\epsilon_k$\algtag{Eq.~\ref{eq:source_alignment}}}
\algrow{10}{\algbar\algbar}{\kw{for} $i=1,\ldots,N-1$ \kw{in parallel do}}
\algrow{11}{\algbar\algbar\algbar}{$R_{k-1,i}\leftarrow X_i^{k-1}[H-1]-r_i X_0^{k-1}[H-1]$\algtag{Eq.~\ref{eq:tail_residual}}}
\algrow{12}{\algbar\algbar\algbar}{$C_i^{k}\leftarrow X_i^{k-1}[E:H]\mathbin{\Vert}(\mathbf{1}_E R_{k-1,i}^{\top}+r_i\epsilon_k)$\algtag{Eq.~\ref{eq:streaming_alignment}}}
\vspace{1.5pt}
\algrow{}{\algbar\algbar}{{\footnotesize\textcolor{algkw}{\textit{$\triangleright$ Parallel reconstruction}}}}
\algrow[\colorbox{secondresult}]{13}{\algbar\algbar}{$V_i\leftarrow v_\theta(C_i^{k},t_i,o_k)$ for $i=0,\ldots,N-1$\algtag{\textcolor{algnavy}{\textbf{1 pass}}}}
\algrow{14}{\algbar\algbar}{$D_i\leftarrow C_i^{k}+r_i V_i$ for $i=0,\ldots,N-1$\algtag{Eq.~\ref{eq:endpoint_prediction}}}
\algrow{15}{\algbar\algbar}{$X_0^{k}\leftarrow C_0^{k}$}
\algrow{16}{\algbar\algbar}{$X_i^{k}\leftarrow b_i C_0^{k}+\textstyle\sum_{j=0}^{i-1}\mathcal{M}_{ij}D_j$ for $i=1,\ldots,N$\algtag{Eq.~\ref{eq:convex_reconstruction}}}
\algrow{17}{\algbar}{Retain $\mathcal{X}_k=\{X_i^{k}\}_{i=0}^{N}$ and execute $X_N^{k}[0:E]$}
\vspace{2.5pt}
{\color{algnavy}\hrule height 0.9pt}
\endgroup
\end{figure}

\subsection{Analysis of Parallel Reconstruction}
\label{sec:supp_reconstruction}

\paragraph{Closed-form weights.}
Unrolling the recurrence in Eq.~\ref{eq:affine_reconstruction} from $X_0'=C_0$ expresses each updated chunk for $1\leq i\leq N$ as a weighted combination of the source and endpoint estimates:
\begin{equation}
    \begin{aligned}
        X_i'&=\left(\prod_{\ell=0}^{i-1}\alpha_\ell\right)C_0\\
        &\quad+\sum_{j=0}^{i-1}(1-\alpha_j)
        \left(\prod_{\ell=j+1}^{i-1}\alpha_\ell\right)D_j,
    \end{aligned}
    \label{eq:convex_reconstruction}
\end{equation}
where an empty product equals one.
Substituting $\alpha_\ell=r_{\ell+1}/r_\ell$ with $r_0=1$ telescopes the products into closed-form source weights $b_i=r_i=1-t_i$ and lower-triangular matrix entries $\mathcal{M}\in\mathbb{R}^{N\times N}$ indexed by rows $i=1,\ldots,N$ and columns $j=0,\ldots,N-1$:
\[
\mathcal{M}_{ij}=\begin{cases}
\dfrac{h_j r_i}{r_j r_{j+1}}, & 0\leq j<i<N,\\[6pt]
\mathbf{1}[j=N-1], & i=N,\\[2pt]
0, & \text{otherwise}.
\end{cases}
\]

\paragraph{Linear flow interpolation.}
Because the nonnegative coefficients in each row satisfy $b_i+\sum_{j=0}^{i-1}\mathcal{M}_{ij}=1$, the endpoint weights in row $i$ sum to $t_i$.
Defining the convex endpoint average $\bar{D}_i=t_i^{-1}\sum_{j=0}^{i-1}\mathcal{M}_{ij}D_j$ for $1\leq i<N$ yields
\[
    X_i'=(1-t_i)C_0+t_i\bar{D}_i.
\]
Every reconstructed intermediate chunk therefore lies on the linear flow-matching path between $C_0$ and the aggregated endpoint $\bar{D}_i$ under $o_k$.

\paragraph{Relation to alternative parallel updates.}
Given identical candidates $C_i$ and velocities $V_i$, independent Euler updates in Section~\ref{sec:parallel_reconstruction}, also known as Jacobi iteration~\cite{tang2024parataa}, advance each chunk from its own candidate:
\begin{equation}
    X_{i+1}^{\mathrm J}=C_i+h_iV_i.
    \label{eq:jacobi_update}
\end{equation}
Substituting $D_i=C_i+r_iV_i$ into Eq.~\ref{eq:affine_reconstruction} relates parallel reconstruction to this independent step:
\begin{equation}
    X_{i+1}'=X_{i+1}^{\mathrm J}+\alpha_i(X_i'-C_i).
    \label{eq:reconstruction_update}
\end{equation}
Since $\alpha_{N-1}=0$, both produce the same immediate output $X_N'=D_{N-1}$, whereas $\alpha_i(X_i'-C_i)$ propagates earlier denoising updates into the retained intermediate chunks.

Cumulative Euler updates instead sum velocities directly from the source via $X_{i+1}^{\mathrm E}=X_i^{\mathrm E}+h_iV_i$ starting from $X_0^{\mathrm E}=C_0$, applying $V_i$ at $X_i^{\mathrm E}$ even though it was evaluated at $C_i$.
By contrast, holding $D_i$ fixed under the local fixed-endpoint approximation adjusts the effective velocity to the reconstructed state:
\begin{equation}
    \widetilde V_i=\frac{D_i-X_i'}{r_i}
    =V_i-\frac{X_i'-C_i}{r_i}.
    \label{eq:corrected_velocity}
\end{equation}
We compare all three update formulations empirically in Section~\ref{sec:supp_reconstruction_choices}.

\paragraph{Fixed-point convergence.}
When the observation $o$ and horizon remain fixed with $E=0$, we have $C_i^{k}=X_i^{k-1}$ and $C_0^{k}=X_0$, so parallel reconstruction recovers the exact $N$-step sequential Euler trajectory $\{X_i^{\star}\}_{i=0}^{N}$ within $N$ passes from any initial intermediate chunks sharing $X_0^{0}=X_0^{\star}$.
Since $X_0^{k}=X_0^{\star}$, Eq.~\ref{eq:reconstruction_update} extends exact agreement $X_i^{k}=X_i^{\star}$ by at least one denoising step per pass until $\{X_i^{\star}\}_{i=0}^{N}$ is reached as a fixed point.

\paragraph{Computational complexity.}
The pipeline itself adds minimal overhead beyond evaluating $v_\theta$.
Storage and streaming alignment require $O(NHd)$ memory and operations per replanning step, while matrix reconstruction in Eq.~\ref{eq:convex_reconstruction} requires $O(N^2Hd)$ operations.

\section{Experimental Protocols}
\label{sec:supp_protocols}

\subsection{Simulation Benchmarks and Evaluation}
\label{sec:supp_evaluation_protocols}

\paragraph{Numerical precision and NFE.}
Within each benchmark, all compared methods share the prediction and execution horizons specified in Section~\ref{sec:experimental_setup} and use the native denoising grid of each policy at the step budget $N$ reported in each table.
Both \method{} and \methodplus{} run on identical checkpoints, initial scenes, and random seeds, using mixed FP16 precision on RoboMimic and BF16 precision on VLAs and WAMs while keeping residuals and retained chunks in FP32.
Because \methodplus{} replaces eager operations with fused and autotuned kernels, minor floating-point accumulation differences under reduced precision can shift individual closed-loop rollouts.
Across every benchmark in Tables~\ref{tab:mfp_task_ci}--\ref{tab:robotwin_ci}, however, the 95\% confidence intervals of \method{} and \methodplus{} remain overlapping.
For adaptive baselines, reported NFE values average denoising forward passes across replanning steps after initialization and round to the nearest integer.

\paragraph{Confidence intervals.}
Tables~\ref{tab:mfp_task_ci}--\ref{tab:robotwin_ci} report 95\% confidence intervals (CIs) over initial scenes using 10,000 bootstrap samples unless an exact binomial interval is noted.
Paired comparisons resample matched scenes jointly to estimate the mean success-rate difference $\Delta p$ in percentage points between \method{} and multi-step Native from unrounded rates.

\paragraph{Benchmark settings.}
Across simulation benchmarks, we follow standard task weightings and episode counts, and compute bootstrap CIs at the finest matched evaluation unit:
\begin{itemize}[leftmargin=*,nosep,topsep=2pt,itemsep=2pt]
    \item \textbf{Google Robot.} Pick Coke Can, Move Near, and the Drawer pair carry equal weight:
    \[
        \bar{s}=\frac{s_{\mathrm{can}}+s_{\mathrm{near}}+(s_{\mathrm{open}}+s_{\mathrm{close}})/2}{3}.
    \]
    Visual Matching spans 300, 240, 108, and 108 episodes for 756 in total, whereas Variant Aggregation spans 825, 600, 189, and 189 episodes for 1,803 in total, with resampling performed within each environment configuration.
    \item \textbf{WidowX.} Spoon on Towel, Carrot on Plate, Stack Green on Yellow, and Eggplant in Basket run for up to 120 environment steps across 24 initial scenes and six matched random seeds per scene, giving 144 episodes per task and 576 in total. Grasp rate records target grasps registered by the simulator, success requires completed placement, and resampling over scenes keeps all six seeds grouped.
    \item \textbf{RoboTwin~2.0.} All 50 tasks are evaluated under clean and randomized conditions with 100 matched episodes per task and condition, totaling 10,000 episodes per method. Tasks carry equal weight, and scenes are resampled within each task and condition.
\end{itemize}

\begin{table*}[!t]
\centering
\begingroup
\renewcommand{\yanze}[1]{#1}
\small
\setlength{\tabcolsep}{4pt}
\resulttable
\newsavebox{\mfptaskcibox}
\newcommand{\mfptaskcitabular}{%
\begin{tabular}{>{\hspace*{\dimexpr3pt-\tabcolsep\relax}}l<{\hspace*{\dimexpr\tabcolsep-3pt\relax}}ccccccc}
\toprule
Method & $N$ & Lift & Can & Square & Hang & Transport & \textbf{Avg.} \\
\midrule
\modelgroup{8}{State observations}
Native & 1 & \ciinterval{0.0}{10.0} & \ciinterval{66.0}{88.0} & \ciinterval{48.0}{76.0} & \ciinterval{6.0}{26.0} & \ciinterval{0.0}{7.1} & \ciinterval{28.0}{36.0} \\
Native & 10 & \ciinterval{76.0}{94.0} & \ciinterval{74.0}{94.0} & \ciinterval{54.0}{80.0} & \ciinterval{14.0}{38.0} & \ciinterval{0.0}{6.0} & \ciinterval{48.4}{57.6} \\
ParaSolver & 10 & \ciinterval{73.3}{94.2} & \ciinterval{70.9}{92.8} & \ciinterval{49.2}{77.1} & \ciinterval{16.2}{42.5} & \ciinterval{0.5}{13.7} & \ciinterval{48.4}{58.0} \\
ParaDiGMS & 10 & \ciinterval{73.3}{94.2} & \ciinterval{70.9}{92.8} & \ciinterval{53.3}{80.5} & \ciinterval{10.0}{33.7} & \ciinterval{0.5}{13.7} & \ciinterval{48.0}{56.8} \\
RTI-DP & 3 & \ciinterval{83.5}{98.7} & \ciinterval{70.9}{92.8} & \ciinterval{53.3}{80.5} & \ciinterval{4.5}{24.3} & \ciinterval{0.1}{10.6} & \ciinterval{48.0}{56.0} \\
A2A & 1 & \ciinterval{49.2}{77.1} & \ciinterval{59.7}{85.4} & \ciinterval{53.3}{80.5} & \ciinterval{2.2}{19.2} & \ciinterval{4.5}{24.3} & \ciinterval{40.4}{50.0} \\
SFP & 1 & \ciinterval{92.9}{100.0} & \ciinterval{8.6}{31.4} & \ciinterval{0.5}{13.7} & \ciinterval{0.0}{7.1} & \ciinterval{0.0}{7.1} & \ciinterval{22.0}{26.8} \\
\addlinespace[1.6pt]
\rowcolor{ablationresult}
\tablemethod{\method{}} & 8 & \ciinterval{84.0}{97.3} & \ciinterval{78.7}{95.3} & \ciinterval{56.0}{74.7} & \ciinterval{48.0}{64.0} & \ciinterval{2.7}{11.3} & \ciinterval{57.9}{64.7} \\
\rowcolor{ablationresult}
\tablemethod{\methodplus{}} & 8 & \ciinterval{85.3}{97.3} & \ciinterval{78.0}{94.0} & \ciinterval{56.0}{76.0} & \ciinterval{43.3}{61.3} & \ciinterval{3.3}{14.0} & \ciinterval{57.5}{64.7} \\
\addlinespace[1.6pt]
\multicolumn{7}{r}{Paired $\Delta p$} & \ciinterval{$+$3.3}{$+$12.9} \\
\midrule
\modelgroup{8}{RGB observations}
Native & 1 & \ciinterval{0.0}{10.0} & \ciinterval{92.9}{100.0} & \ciinterval{76.0}{94.0} & \ciinterval{8.0}{30.0} & \ciinterval{2.0}{20.0} & \ciinterval{40.4}{47.2} \\
Native & 10 & \ciinterval{92.9}{100.0} & \ciinterval{92.9}{100.0} & \ciinterval{76.0}{94.0} & \ciinterval{6.0}{24.0} & \ciinterval{0.0}{14.0} & \ciinterval{58.4}{64.4} \\
ParaSolver & 10 & \ciinterval{92.9}{100.0} & \ciinterval{83.5}{98.7} & \ciinterval{73.3}{94.2} & \ciinterval{1.3}{16.5} & \ciinterval{8.6}{31.4} & \ciinterval{57.6}{64.4} \\
ParaDiGMS & 10 & \ciinterval{92.9}{100.0} & \ciinterval{92.9}{100.0} & \ciinterval{73.3}{94.2} & \ciinterval{0.5}{13.7} & \ciinterval{5.8}{26.7} & \ciinterval{58.0}{63.6} \\
RTI-DP & 3 & \ciinterval{92.9}{100.0} & \ciinterval{92.9}{100.0} & \ciinterval{70.9}{92.8} & \ciinterval{7.2}{29.1} & \ciinterval{11.5}{36.0} & \ciinterval{60.8}{68.0} \\
A2A & 1 & \ciinterval{92.9}{100.0} & \ciinterval{78.2}{96.7} & \ciinterval{75.7}{95.5} & \ciinterval{14.6}{40.3} & \ciinterval{3.3}{21.8} & \ciinterval{59.2}{66.8} \\
SFP & 1 & \ciinterval{89.4}{99.9} & \ciinterval{64.0}{88.5} & \ciinterval{70.9}{92.8} & \ciinterval{0.5}{13.7} & \ciinterval{1.3}{16.5} & \ciinterval{50.4}{57.6} \\
\addlinespace[1.6pt]
\rowcolor{ablationresult}
\tablemethod{\method{}} & 8 & \ciinterval{92.9}{100.0} & \ciinterval{92.9}{100.0} & \ciinterval{80.7}{96.0} & \ciinterval{12.7}{28.0} & \ciinterval{7.3}{21.3} & \ciinterval{62.0}{67.3} \\
\rowcolor{ablationresult}
\tablemethod{\methodplus{}} & 8 & \ciinterval{92.9}{100.0} & \ciinterval{92.9}{100.0} & \ciinterval{79.3}{95.3} & \ciinterval{10.7}{26.0} & \ciinterval{12.0}{27.3} & \ciinterval{62.3}{67.7} \\
\addlinespace[1.6pt]
\multicolumn{7}{r}{Paired $\Delta p$} & \ciinterval{$+$0.8}{$+$6.1} \\
\bottomrule
\end{tabular}%
}
\sbox{\mfptaskcibox}{\mfptaskcitabular}
\addtolength{\tabcolsep}{\dimexpr(\textwidth-\wd\mfptaskcibox)/16\relax}
\sbox{\mfptaskcibox}{\mfptaskcitabular}
\captionsetup{type=table,width=\textwidth}
\caption{\textbf{Confidence intervals on RoboMimic.}
95\% CIs for the success rates (\%) in Table~\ref{tab:mfp_results}, where Hang denotes Tool Hang.
Shaded rows mark \method{} and \methodplus{}, and each block ends with a paired 95\% CI for $\Delta p=p_{\text{\method{}}}-p_{\text{Native}}$ against ten-step Native in percentage points.}
\label{tab:mfp_task_ci}
\usebox{\mfptaskcibox}
\endgroup

\end{table*}

\subsection{RoboMimic and Baseline Configurations}
\label{sec:supp_mfp_protocols}

\paragraph{Evaluation protocol.}
All RoboMimic methods are evaluated on 50 matched initial scenes per task, with equal weighting across the five tasks in Table~\ref{tab:mfp_results}.
We evaluate Native with a zero source and run it and the other baselines once per scene.
For \method{} and \methodplus{}, we use three matched random seeds per scene for the Gaussian tail noise, giving 150 episodes per task for each method.
Accordingly, Table~\ref{tab:mfp_task_ci} computes bootstrap CIs over scenes for Native and both \method{} variants, keeping the three seeds of each scene grouped together and falling back to exact binomial bounds over the 50 scenes at 0\% or 100\%.
For the remaining baselines, per-task intervals use exact binomial bounds while the five-task average uses bootstrapping over scenes.

\paragraph{Parallel samplers.}
At each replanning step, ParaDiGMS and ParaSolver generate the action chunk from scratch.
Both start from zero on RoboMimic in Table~\ref{tab:mfp_results} and from freshly sampled Gaussian noise on SimplerEnv in Table~\ref{tab:vla_results}.
Under their full budgets with an RMS step tolerance of $10^{-5}$, ParaDiGMS runs up to 32 Picard passes over the full $N$-step window.
ParaSolver instead splits the denoising grid into subintervals, using five two-step subintervals with two coarse initialization passes on RoboMimic, for $2+2K$ passes over $K$ iterations, and two subintervals with one coarse pass on SimplerEnv.
Under the one-pass budget of $\mathrm{NFE}=1$ on SimplerEnv, both methods drop coarse initialization and apply a single parallel update from the source across all $N$ grid points, reducing algebraically to summing Euler steps evaluated at the source.
On GR00T N1.7 this yields identical outcomes across both methods, whereas on Xiaomi Robotics 0 minor floating-point summation differences between the two implementations and BF16 output rounding produce small closed-loop rollout variations.

\paragraph{Warm-start baseline.}
Training-free RTI-DP initializes the first chunk of each episode using the native multi-step solver.
At subsequent steps, it shifts the previous clean chunk by $E$ and repeats the final active action across the exposed tail.
It then integrates to $t=1$ in three Euler steps from $t_{\mathrm{start}}=0.7$ on RoboMimic for $\mathrm{NFE}=3$, or in one step from $t_{\mathrm{start}}=0.75$ on SimplerEnv for $\mathrm{NFE}=1$.

\paragraph{Trained streaming baselines.}
For the trained baselines on RoboMimic, we train A2A and SFP on the shared MLP backbone with the native RGB encoder frozen for 300k updates at batch size 256.
A2A encodes causal proprioceptive history into a learned source and generates each chunk in one pass after four initialization steps at episode start.
SFP starts piecewise linear paths from the previously executed action with noise scale $\sigma=0.2$ and integrates one step per executed action, giving $\mathrm{NFE}=E=4$.

\paragraph{Action smoothness and continuity.}
\label{sec:supp_command_continuity}
To evaluate trajectory smoothness in Figure~\ref{fig:command_continuity}, we compare eight-step Native against \method{} at $N=8$ in FP32 without engine acceleration on state-based RoboMimic tasks.
Each method runs across 50 scenes and three matched Gaussian noise seeds per task, totaling 750 episodes.
Let $u_{k,j}\in[-1,1]^{d_{\mathrm{tr}}}$ denote the normalized translational command at step $j$ of executed chunk $k$, with $d_{\mathrm{tr}}=3$ for single-arm tasks and $d_{\mathrm{tr}}=6$ for Transport.
Over $K$ chunks spanning 400 steps on Lift, Can, and Square and 700 steps on Tool Hang and Transport, within-chunk variation $W$ and boundary jump $B$ measure per-coordinate RMS differences:
\[
\begin{aligned}
W&=\frac{1}{K(E-1)\sqrt{d_{\mathrm{tr}}}}\sum_{k=0}^{K-1}\sum_{j=0}^{E-2}
\lVert u_{k,j+1}-u_{k,j}\rVert_2,\\
B&=\frac{1}{(K-1)\sqrt{d_{\mathrm{tr}}}}\sum_{k=0}^{K-2}
\lVert u_{k+1,0}-u_{k,E-1}\rVert_2,
\end{aligned}
\]
averaged across seeds within each scene and then equally across scenes and tasks.

\begin{table}[!t]
\centering
\centering
\begingroup
\fontsize{8.5pt}{10.2pt}\selectfont
\resulttable
\renewcommand{\arraystretch}{1.12}
\setlength{\tabcolsep}{1.2pt}
\captionsetup{type=table,width=\columnwidth}
\caption{\textbf{Confidence intervals for VLAs on SimplerEnv.}
We report 95\% CIs for the mean success rates (\%) in Table~\ref{tab:vla_results}.
Shaded rows mark \method{} and \methodplus{}. Paired $\Delta p$ gives the 95\% CI for $p_{\text{\method{}}}-p_{\text{Native}}$ against multi-step Native at the same $N$ in percentage points.}
\label{tab:success_ci}
\begin{shadedtabular}{\columnwidth}{6}{lccccc}
\toprule
 & & & \multicolumn{2}{c}{\textbf{Google Robot}} & \\
\cmidrule(lr){4-5}
\multirow{-2}{*}{Method} & \multirow{-2}{*}{$N$} & \multirow{-2}{*}{NFE} & VM & VA & \multirow{-2}{*}{WidowX} \\
\midrule
\modelgroup{6}{Xiaomi Robotics 0}
Native & 1 & 1 & \ciinterval{82.7}{85.5} & \ciinterval{68.0}{71.8} & \ciinterval{55.4}{68.2} \\
Native & 5 & 5 & \ciinterval{87.4}{89.7} & \ciinterval{70.7}{74.5} & \ciinterval{54.9}{66.7} \\
ParaSolver & 5 & 7 & \ciinterval{86.2}{88.7} & \ciinterval{70.6}{74.4} & \ciinterval{56.1}{67.5} \\
ParaSolver & 5 & 1 & \ciinterval{79.5}{83.1} & \ciinterval{67.4}{71.4} & \ciinterval{58.9}{69.6} \\
ParaDiGMS & 5 & 6 & \ciinterval{85.3}{87.9} & \ciinterval{70.6}{74.4} & \ciinterval{56.1}{68.1} \\
ParaDiGMS & 5 & 1 & \ciinterval{80.8}{84.3} & \ciinterval{68.0}{71.9} & \ciinterval{58.2}{68.9} \\
RTI-DP & 1 & 1 & \ciinterval{11.5}{15.1} & \ciinterval{12.6}{15.5} & \ciinterval{66.7}{80.2} \\
\addlinespace[1.6pt]
\rowcolor{ablationresult}
\tablemethod{\method{}} & 5 & 1 & \ciinterval{88.0}{90.4} & \ciinterval{74.1}{77.7} & \ciinterval{72.9}{84.0} \\
\rowcolor{ablationresult}
\tablemethod{\methodplus{}} & 5 & 1 & \ciinterval{87.2}{89.9} & \ciinterval{73.7}{77.3} & \ciinterval{67.0}{79.5} \\
\addlinespace[1.6pt]
\multicolumn{3}{l}{Paired $\Delta p$} & \ciinterval{$-$0.3}{$+$1.5} & \ciinterval{$+$1.7}{$+$4.8} & \ciinterval{$+$11.8}{$+$24.0} \\
\midrule
\modelgroup{6}{GR00T N1.7}
Native & 1 & 1 & \ciinterval{71.3}{74.7} & \ciinterval{55.6}{58.1} & \ciinterval{27.8}{41.7} \\
Native & 4 & 4 & \ciinterval{75.8}{78.8} & \ciinterval{61.4}{64.6} & \ciinterval{32.5}{46.4} \\
ParaSolver & 4 & 5 & \ciinterval{74.7}{77.8} & \ciinterval{61.6}{64.7} & \ciinterval{30.2}{43.9} \\
ParaSolver & 4 & 1 & \ciinterval{28.6}{33.7} & \ciinterval{21.3}{25.0} & \ciinterval{12.5}{19.3} \\
ParaDiGMS & 4 & 5 & \ciinterval{75.0}{78.3} & \ciinterval{62.5}{65.8} & \ciinterval{31.8}{45.5} \\
ParaDiGMS & 4 & 1 & \ciinterval{28.6}{33.7} & \ciinterval{21.3}{25.0} & \ciinterval{12.5}{19.3} \\
RTI-DP & 1 & 1 & \ciinterval{21.4}{25.6} & \ciinterval{20.4}{23.6} & \ciinterval{10.6}{19.8} \\
\addlinespace[1.6pt]
\rowcolor{ablationresult}
\tablemethod{\method{}} & 4 & 1 & \ciinterval{75.6}{78.6} & \ciinterval{65.6}{69.0} & \ciinterval{35.8}{50.2} \\
\rowcolor{ablationresult}
\tablemethod{\methodplus{}} & 4 & 1 & \ciinterval{76.7}{79.5} & \ciinterval{63.9}{67.3} & \ciinterval{35.9}{49.5} \\
\addlinespace[1.6pt]
\multicolumn{3}{l}{Paired $\Delta p$} & \ciinterval{$-$1.8}{$+$1.5} & \ciinterval{$+$2.5}{$+$6.1} & \ciinterval{$-$0.7}{$+$8.0} \\
\bottomrule
\end{shadedtabular}
\endgroup

\end{table}

\begin{table}[!t]
\centering
\centering
\begingroup
\small
\resulttable
\setlength{\tabcolsep}{3pt}
\captionsetup{type=table,width=\columnwidth}
\caption{\textbf{Confidence intervals for WAMs on RoboTwin~2.0.}
We report 95\% CIs for the mean success rates (\%) across 50 tasks in clean and randomized conditions in Table~\ref{tab:wam_results}.
Shaded rows mark \method{} and \methodplus{}. Paired $\Delta p$ gives the 95\% CI for $p_{\text{\method{}}}-p_{\text{Native}}$ against ten-step Native in percentage points.}
\label{tab:robotwin_ci}
\begin{shadedtabular}{\columnwidth}{5}{lcccc}
\toprule
Method & $N$ & NFE & Fast-WAM & OpenWAM \\
\midrule
Native & 1 & 1 & \ciinterval{40.0}{41.6} & \ciinterval{47.6}{49.2} \\
Native & 10 & 10 & \ciinterval{88.8}{90.0} & \ciinterval{81.4}{82.8} \\
\addlinespace[1.6pt]
\rowcolor{ablationresult}
\tablemethod{\method{}} & 10 & 1 & \ciinterval{90.5}{91.5} & \ciinterval{87.8}{88.9} \\
\rowcolor{ablationresult}
\tablemethod{\methodplus{}} & 10 & 1 & \ciinterval{90.6}{91.6} & \ciinterval{86.9}{88.0} \\
\addlinespace[1.6pt]
\multicolumn{3}{l}{Paired $\Delta p$} & \ciinterval{$+$1.0}{$+$2.2} & \ciinterval{$+$5.5}{$+$6.9} \\
\bottomrule
\end{shadedtabular}
\endgroup

\end{table}

\begin{table*}[!t]
\centering
\begingroup
\small
\setlength{\tabcolsep}{5pt}
\resulttable
\captionsetup{type=table,width=\textwidth}
\caption{\textbf{Latency comparison with engine-accelerated Native baselines.}
Median end-to-end action-generation latency (ms, $\downarrow$) on an A100, where FM policies use RGB observations.
Native uses $N=8,5,4,10,10$ sequential steps respectively with w/o engine values from Table~\ref{tab:hardware_ablation}, 1-step denotes single-step Native at $N=1$, and $\Delta$ reports the relative latency change (\%) of \methodplus{} over w/ engine 1-step from unrounded medians.}
\label{tab:native_engine_latency}
\label{tab:single_step_latency}
\begin{shadedtabular}{\textwidth}{7}{@{\hspace{3pt}}l<{\hspace{\tabcolsep}}S[table-format=3.2,round-precision=2]*{4}{S[table-format=2.2,round-precision=2]}r}
\toprule
 & \multicolumn{2}{c}{\textbf{w/o engine}} & \multicolumn{3}{c}{\textbf{w/ engine}} & \\
\cmidrule(lr){2-3}\cmidrule(lr){4-6}
\multirow{-2}{*}{Model} & {Native} & {1-step} & {Native} & {1-step} & {\tablemethod{\methodplus{}}} & \multirow{-2}{*}{$\Delta$ (\%)} \\
\midrule
FM policies & 25.05 & 9.19 & 3.47 & 0.93 & 0.99 & $+6.1$ \\
Xiaomi Robotics 0 & 131.12 & 66.08 & 17.50 & 12.54 & 12.68 & $+1.1$ \\
GR00T N1.7 & 111.73 & 52.75 & 16.39 & 8.90 & 9.77 & $+9.8$ \\
OpenWAM & 447.08 & 99.85 & 49.12 & 17.50 & 19.40 & $+10.8$ \\
Fast-WAM & 503.53 & 87.41 & 51.83 & 14.80 & 16.62 & $+12.3$ \\
\bottomrule
\end{shadedtabular}
\endgroup

\end{table*}

\subsection{Real-World Experimental Setup}
\label{sec:supp_real_world_protocols}

\paragraph{Hardware and control setup.}
All real-world experiments deploy GR00T N1.7 on a 7-DoF Franka arm driven by a workstation with an Intel Core Ultra 9 285K CPU and an NVIDIA RTX 4090 GPU.
For each task, the policy is trained on 100 demonstrations collected via SpaceMouse for hockey and car following and via GELLO for bottle grasping and conveyor stacking.
During execution, tabletop and wrist Intel RealSense cameras stream $960\times540$ RGB frames at 60\,fps, resized to $256\times256$, alongside a 24D proprioceptive state of joint positions, joint velocities, end-effector pose, and gripper width.
From these inputs, the policy outputs 60\,Hz action chunks containing 6D Cartesian velocity and a gripper command with horizon $H=16$ and execution step $E=1$, tracked by a 180\,Hz low-level controller.
All evaluated methods, including engine-accelerated Native in Section~\ref{sec:supp_real_world_native_engine}, share the same synchronous control loop. At each replanning step, the policy generates a chunk from the latest observation and dispatches its first action, with a target control interval of 16.67\,ms. Inference within this interval sustains 60\,Hz control, whereas longer passes delay the next command update until completion.
With and without the execution engine, Native generates each chunk in four sequential denoising steps, whereas \method{} advances four denoising states in one batched forward pass per replanning step after initialization.

\paragraph{Evaluation metrics and annotation.}
Each method runs 50 episodes per task under the success criteria in Section~\ref{sec:experimental_setup}, totaling 500 launched pucks in hockey and 1,000\,s of motion in car following.
To evaluate target visibility in car following, we sample wrist-camera frames uniformly at 10\,fps and classify each frame independently with GPT 6.1 Terra under a fixed prompt into \emph{visible}, \emph{not visible}, or \emph{uncertain}, counting partial or edge views as visible.
Every full 60\,fps video is then inspected manually to resolve uncertain labels and visibility transitions.

\subsection{Latency Benchmarking and Execution Engine}
\label{sec:supp_hardware_ablation}

\paragraph{Benchmarking protocol.}
We benchmark end-to-end action-generation latency in Table~\ref{tab:hardware_ablation} on an exclusive NVIDIA A100-SXM4-80GB GPU at batch size 1, running 48 warmup and 120 timed requests per configuration.
Each measurement spans from CPU observations to decoded CPU actions after GPU synchronization.
It includes preprocessing, host-to-device transfers, observation encoding, denoising, and pipeline maintenance, while excluding simulator steps and one-time setup such as compilation, graph capture, and autotuning.
These benchmarks use RGB Lift for FM policies, Pick Coke Can for VLAs, and Lift Pot for WAMs, and Figure~\ref{fig:fastwam_scaling} repeats the same timing protocol three times per $N$.

\paragraph{Optimization stages.}
The cumulative stages of Table~\ref{tab:hardware_ablation}, from \method{} at C0 to \methodplus{} at C5, group into the three levels of Section~\ref{sec:execution_engine}:
\begin{itemize}[leftmargin=1.35em,labelsep=0.4em,nosep,topsep=2pt,itemsep=2pt]
    \item[\circnum{1}] \textbf{Runtime.} \emph{CUDA graphs} at C1 capture the static encoder and denoising graph for replay, and \emph{I/O optimization} at C3 streamlines device transfers, reuses buffers, and overlaps video VAE calls in WAMs.
    \item[\circnum{2}] \textbf{Shared computation.} \emph{Invariant precomputation} at C2 caches timestep embeddings, projections, and $\mathcal{M}$ offline, while observation conditioning runs once per replanning step and feeds all $N$ chunks.
    \item[\circnum{3}] \textbf{Kernels.} \emph{Operator fusion} at C4 merges packed projections, normalization, activation, and parallel reconstruction into custom kernels and prunes unused outputs, while \emph{kernel autotuning} at C5 selects the fastest profiled plans before timing.
\end{itemize}

\subsection{Component Ablation Details}
\label{sec:supp_component_ablation}

Table~\ref{tab:component_ablation} evaluates four ablated variants of \method{} on Xiaomi Robotics 0 under the Google Robot VM and VA setup of Table~\ref{tab:vla_results}:
\begin{itemize}[leftmargin=*,nosep,topsep=2pt,itemsep=2pt]
    \item \emph{w/o rolling pipeline} retains only the source and denoised output across replanning steps, linearly interpolating intermediate chunks before alignment.
    \item \emph{w/o parallel denoising} sets $N=1$, reducing generation to a single denoising step per pass.
    \item \emph{w/o streaming alignment} disables chunk shifting and tail extension as the horizon advances.
    \item \emph{w/o parallel reconstruction} keeps intermediate chunks frozen at their aligned candidates $C_i$ for $0\leq i<N$ without incorporating velocity updates under $o_k$, updating only the output chunk $X_N'=C_{N-1}+h_{N-1}V_{N-1}$.
\end{itemize}

\section{Additional Results}
\label{sec:supp_results}

\subsection{Confidence Intervals for Task Success}
\label{sec:supp_uncertainty}

Across all simulation benchmarks, bootstrap confidence intervals show that \method{} matches or exceeds multi-step Native success rates in one forward pass.
In Tables~\ref{tab:mfp_task_ci} and~\ref{tab:robotwin_ci}, the paired intervals for $\Delta p$ lie strictly above zero on state and RGB RoboMimic as well as both RoboTwin~2.0 WAMs.
Table~\ref{tab:success_ci} also shows strictly positive intervals on Google Robot VA for both VLAs and on WidowX for Xiaomi Robotics 0.
On Google Robot VM and GR00T N1.7 WidowX, the intervals straddle zero, yielding statistically indistinguishable success at single-pass cost.

\subsection{Comparison with Engine-Accelerated Native}
\label{sec:supp_native_engine}
\label{sec:supp_single_step_latency}

Even when Native runs on the same execution engine, \methodplus{} stays 1.4--3.5$\times$ faster across all five evaluated policies while nearly matching single-pass latency.
Under the A100 protocol in Section~\ref{sec:supp_hardware_ablation}, Table~\ref{tab:native_engine_latency} shows the largest gains on multi-step WAMs and FM policies, where iterative denoising dominates runtime.
It cuts Fast-WAM latency from 51.83\,ms to 16.62\,ms and OpenWAM from 49.12\,ms to 19.40\,ms.
Compared with engine-accelerated one-step Native, \methodplus{} adds only 1.1--12.3\% overhead across the five models while avoiding the severe success-rate drop of one-step Native in Tables~\ref{tab:mfp_results} and~\ref{tab:wam_results}.

\begin{table*}[p]
\centering
\begingroup
\footnotesize
\setlength{\tabcolsep}{2.4pt}
\resulttable
\renewcommand{\arraystretch}{1}
\setlength{\aboverulesep}{1.2pt}
\setlength{\belowrulesep}{1.5pt}
\captionsetup{type=table,width=\textwidth,skip=4pt}
\caption{\textbf{WAM success rates on 50 RoboTwin~2.0 tasks} (\%, $\uparrow$, 100 episodes per cell).
1-step denotes Native at $N=1$. Native, OF (\method{}), and OF+ (\methodplus{}) use $N=10$.
Shading marks the \resultranklegend{} rates for each task, model, and condition.}
\label{tab:robotwin50_results}
\begin{shadedtabular}{\textwidth}{17}{l*{4}{r}!{\hspace{2pt}}*{4}{r}!{\hspace{4pt}}*{4}{r}!{\hspace{2pt}}*{4}{r}}
\toprule
 & \multicolumn{8}{c}{\textbf{Fast-WAM}} & \multicolumn{8}{c}{\textbf{OpenWAM}} \\
\cmidrule(lr){2-9}\cmidrule(lr){10-17}
 & \multicolumn{4}{c}{Clean} & \multicolumn{4}{c}{Randomized} & \multicolumn{4}{c}{Clean} & \multicolumn{4}{c}{Randomized} \\
\cmidrule(lr){2-5}\cmidrule(lr){6-9}\cmidrule(lr){10-13}\cmidrule(lr){14-17}
Task & 1-step & Native & \tablemethod{OF} & \tablemethod{OF+} & 1-step & Native & \tablemethod{OF} & \tablemethod{OF+} & 1-step & Native & \tablemethod{OF} & \tablemethod{OF+} & 1-step & Native & \tablemethod{OF} & \tablemethod{OF+} \\
\midrule
Adjust Bottle & \cellcolor{secondresult} 71 & \cellcolor{bestresult} 100 & \cellcolor{bestresult} 100 & \cellcolor{bestresult} 100 & \cellcolor{secondresult} 66 & \cellcolor{bestresult} 100 & \cellcolor{bestresult} 100 & \cellcolor{bestresult} 100 & \cellcolor{secondresult} 95 & \cellcolor{bestresult} 100 & \cellcolor{bestresult} 100 & \cellcolor{bestresult} 100 & 93 & \cellcolor{secondresult} 95 & \cellcolor{bestresult} 99 & \cellcolor{bestresult} 99 \\
Beat Block Hammer & 42 & \cellcolor{secondresult} 99 & \cellcolor{bestresult} 100 & \cellcolor{secondresult} 99 & \cellcolor{secondresult} 60 & \cellcolor{bestresult} 99 & \cellcolor{bestresult} 99 & \cellcolor{bestresult} 99 & 40 & 77 & \cellcolor{bestresult} 89 & \cellcolor{secondresult} 82 & 48 & 82 & \cellcolor{bestresult} 92 & \cellcolor{secondresult} 87 \\
Blocks Ranking RGB & 30 & \cellcolor{secondresult} 99 & \cellcolor{secondresult} 99 & \cellcolor{bestresult} 100 & \cellcolor{secondresult} 25 & \cellcolor{bestresult} 100 & \cellcolor{bestresult} 100 & \cellcolor{bestresult} 100 & 58 & \cellcolor{secondresult} 96 & \cellcolor{bestresult} 100 & \cellcolor{bestresult} 100 & 57 & \cellcolor{secondresult} 97 & \cellcolor{bestresult} 99 & \cellcolor{bestresult} 99 \\
Blocks Ranking Size & 23 & 94 & \cellcolor{bestresult} 97 & \cellcolor{secondresult} 95 & 24 & \cellcolor{secondresult} 97 & \cellcolor{bestresult} 98 & \cellcolor{secondresult} 97 & 34 & 84 & \cellcolor{bestresult} 95 & \cellcolor{secondresult} 86 & 39 & 81 & \cellcolor{secondresult} 85 & \cellcolor{bestresult} 87 \\
Click Alarmclock & \cellcolor{bestresult} 84 & 63 & 78 & \cellcolor{secondresult} 82 & 90 & 85 & \cellcolor{bestresult} 93 & \cellcolor{secondresult} 91 & 70 & \cellcolor{bestresult} 78 & \cellcolor{secondresult} 72 & \cellcolor{secondresult} 72 & 75 & \cellcolor{bestresult} 88 & \cellcolor{secondresult} 85 & 80 \\
Click Bell & 90 & \cellcolor{bestresult} 94 & 89 & \cellcolor{secondresult} 92 & 92 & \cellcolor{secondresult} 94 & \cellcolor{bestresult} 95 & 93 & 25 & 85 & \cellcolor{bestresult} 95 & \cellcolor{secondresult} 94 & 18 & 74 & \cellcolor{secondresult} 80 & \cellcolor{bestresult} 82 \\
Dump Bin Bigbin & \cellcolor{secondresult} 49 & \cellcolor{bestresult} 98 & \cellcolor{bestresult} 98 & \cellcolor{bestresult} 98 & 38 & 96 & \cellcolor{bestresult} 99 & \cellcolor{secondresult} 98 & 84 & 88 & \cellcolor{secondresult} 90 & \cellcolor{bestresult} 93 & 80 & 87 & \cellcolor{bestresult} 95 & \cellcolor{secondresult} 94 \\
Grab Roller & \cellcolor{secondresult} 80 & \cellcolor{bestresult} 100 & \cellcolor{bestresult} 100 & \cellcolor{bestresult} 100 & \cellcolor{secondresult} 72 & \cellcolor{bestresult} 100 & \cellcolor{bestresult} 100 & \cellcolor{bestresult} 100 & 96 & 81 & \cellcolor{bestresult} 100 & \cellcolor{secondresult} 99 & 85 & 83 & \cellcolor{bestresult} 98 & \cellcolor{secondresult} 97 \\
Handover Block & 30 & 92 & \cellcolor{bestresult} 98 & \cellcolor{secondresult} 94 & 20 & 72 & \cellcolor{bestresult} 88 & \cellcolor{secondresult} 86 & 0 & 74 & \cellcolor{bestresult} 96 & \cellcolor{secondresult} 90 & 1 & 71 & \cellcolor{bestresult} 80 & \cellcolor{secondresult} 78 \\
Handover Mic & 12 & \cellcolor{bestresult} 95 & \cellcolor{bestresult} 95 & \cellcolor{secondresult} 93 & 8 & \cellcolor{secondresult} 95 & 93 & \cellcolor{bestresult} 96 & 65 & 78 & \cellcolor{bestresult} 87 & \cellcolor{secondresult} 82 & 51 & 79 & \cellcolor{bestresult} 93 & \cellcolor{secondresult} 86 \\
\addlinespace[2.5pt]
Hanging Mug & 19 & 55 & \cellcolor{bestresult} 64 & \cellcolor{secondresult} 60 & 16 & \cellcolor{secondresult} 47 & \cellcolor{secondresult} 47 & \cellcolor{bestresult} 49 & 2 & 31 & \cellcolor{secondresult} 35 & \cellcolor{bestresult} 38 & 7 & 25 & \cellcolor{secondresult} 40 & \cellcolor{bestresult} 42 \\
Lift Pot & 37 & 96 & \cellcolor{secondresult} 97 & \cellcolor{bestresult} 98 & 42 & \cellcolor{secondresult} 98 & \cellcolor{bestresult} 99 & \cellcolor{bestresult} 99 & 34 & \cellcolor{bestresult} 100 & 98 & \cellcolor{secondresult} 99 & 37 & \cellcolor{secondresult} 98 & \cellcolor{bestresult} 100 & 95 \\
Move Can Pot & 31 & 95 & \cellcolor{secondresult} 97 & \cellcolor{bestresult} 98 & 41 & 94 & \cellcolor{bestresult} 98 & \cellcolor{secondresult} 97 & 43 & \cellcolor{secondresult} 94 & \cellcolor{bestresult} 98 & \cellcolor{bestresult} 98 & 38 & \cellcolor{secondresult} 86 & \cellcolor{bestresult} 91 & \cellcolor{bestresult} 91 \\
Move Pillbottle Pad & 20 & \cellcolor{bestresult} 100 & \cellcolor{bestresult} 100 & \cellcolor{secondresult} 99 & 33 & 98 & \cellcolor{secondresult} 99 & \cellcolor{bestresult} 100 & 45 & 92 & \cellcolor{secondresult} 95 & \cellcolor{bestresult} 96 & 32 & 87 & \cellcolor{bestresult} 98 & \cellcolor{secondresult} 97 \\
Move Playingcard Away & 96 & \cellcolor{secondresult} 99 & \cellcolor{secondresult} 99 & \cellcolor{bestresult} 100 & \cellcolor{secondresult} 96 & \cellcolor{bestresult} 99 & \cellcolor{bestresult} 99 & \cellcolor{bestresult} 99 & 75 & 92 & \cellcolor{bestresult} 98 & \cellcolor{secondresult} 97 & 87 & 92 & \cellcolor{bestresult} 97 & \cellcolor{secondresult} 94 \\
Move Stapler Pad & 5 & \cellcolor{secondresult} 79 & \cellcolor{secondresult} 79 & \cellcolor{bestresult} 88 & 9 & 62 & \cellcolor{bestresult} 75 & \cellcolor{secondresult} 72 & 30 & 82 & \cellcolor{secondresult} 84 & \cellcolor{bestresult} 85 & 28 & \cellcolor{secondresult} 80 & \cellcolor{bestresult} 87 & 77 \\
Open Laptop & 17 & 95 & \cellcolor{secondresult} 97 & \cellcolor{bestresult} 98 & 37 & \cellcolor{secondresult} 97 & \cellcolor{secondresult} 97 & \cellcolor{bestresult} 98 & 86 & \cellcolor{secondresult} 98 & \cellcolor{bestresult} 100 & \cellcolor{bestresult} 100 & 87 & 98 & \cellcolor{bestresult} 100 & \cellcolor{secondresult} 99 \\
Open Microwave & 0 & 83 & \cellcolor{bestresult} 89 & \cellcolor{secondresult} 88 & 0 & 58 & \cellcolor{bestresult} 65 & \cellcolor{secondresult} 62 & 23 & 80 & \cellcolor{bestresult} 85 & \cellcolor{secondresult} 82 & 12 & \cellcolor{bestresult} 68 & \cellcolor{secondresult} 66 & \cellcolor{secondresult} 66 \\
Pick Diverse Bottles & \cellcolor{secondresult} 45 & \cellcolor{bestresult} 87 & \cellcolor{bestresult} 87 & \cellcolor{bestresult} 87 & 43 & \cellcolor{bestresult} 88 & \cellcolor{secondresult} 86 & \cellcolor{bestresult} 88 & 19 & 67 & \cellcolor{secondresult} 85 & \cellcolor{bestresult} 86 & 20 & 67 & \cellcolor{secondresult} 77 & \cellcolor{bestresult} 78 \\
Pick Dual Bottles & 43 & 95 & \cellcolor{secondresult} 96 & \cellcolor{bestresult} 97 & 48 & \cellcolor{secondresult} 95 & \cellcolor{bestresult} 96 & \cellcolor{secondresult} 95 & 23 & 76 & \cellcolor{secondresult} 86 & \cellcolor{bestresult} 88 & 22 & 74 & \cellcolor{secondresult} 88 & \cellcolor{bestresult} 89 \\
\addlinespace[2.5pt]
Place A2B Left & 89 & \cellcolor{secondresult} 94 & \cellcolor{bestresult} 96 & \cellcolor{secondresult} 94 & \cellcolor{secondresult} 81 & \cellcolor{bestresult} 98 & \cellcolor{bestresult} 98 & \cellcolor{bestresult} 98 & 76 & \cellcolor{secondresult} 94 & \cellcolor{bestresult} 96 & 93 & \cellcolor{secondresult} 69 & \cellcolor{bestresult} 91 & \cellcolor{bestresult} 91 & \cellcolor{bestresult} 91 \\
Place A2B Right & 75 & \cellcolor{bestresult} 96 & \cellcolor{bestresult} 96 & \cellcolor{secondresult} 94 & 72 & \cellcolor{secondresult} 96 & \cellcolor{bestresult} 97 & \cellcolor{secondresult} 96 & 80 & \cellcolor{secondresult} 89 & \cellcolor{bestresult} 97 & \cellcolor{bestresult} 97 & 79 & 89 & \cellcolor{secondresult} 95 & \cellcolor{bestresult} 97 \\
Place Bread Basket & 67 & \cellcolor{bestresult} 96 & \cellcolor{secondresult} 95 & \cellcolor{bestresult} 96 & 63 & \cellcolor{bestresult} 91 & \cellcolor{secondresult} 89 & 88 & 58 & 84 & \cellcolor{secondresult} 92 & \cellcolor{bestresult} 94 & 68 & 89 & \cellcolor{bestresult} 96 & \cellcolor{secondresult} 94 \\
Place Bread Skillet & 33 & \cellcolor{secondresult} 91 & \cellcolor{bestresult} 95 & 89 & 16 & \cellcolor{secondresult} 90 & \cellcolor{bestresult} 92 & \cellcolor{secondresult} 90 & 52 & \cellcolor{secondresult} 86 & \cellcolor{bestresult} 91 & \cellcolor{bestresult} 91 & \cellcolor{secondresult} 39 & \cellcolor{bestresult} 91 & \cellcolor{bestresult} 91 & \cellcolor{bestresult} 91 \\
Place Burger Fries & 72 & \cellcolor{secondresult} 97 & 96 & \cellcolor{bestresult} 98 & 71 & \cellcolor{secondresult} 96 & \cellcolor{secondresult} 96 & \cellcolor{bestresult} 99 & 81 & \cellcolor{secondresult} 96 & \cellcolor{bestresult} 97 & 94 & 84 & \cellcolor{secondresult} 97 & 96 & \cellcolor{bestresult} 98 \\
Place Can Basket & 30 & \cellcolor{bestresult} 72 & \cellcolor{secondresult} 68 & 65 & 25 & \cellcolor{bestresult} 74 & \cellcolor{secondresult} 71 & 68 & 31 & 66 & \cellcolor{bestresult} 78 & \cellcolor{secondresult} 69 & 22 & 64 & \cellcolor{secondresult} 69 & \cellcolor{bestresult} 75 \\
Place Cans Plasticbox & 29 & \cellcolor{secondresult} 99 & \cellcolor{bestresult} 100 & \cellcolor{secondresult} 99 & 20 & 98 & \cellcolor{bestresult} 100 & \cellcolor{secondresult} 99 & 13 & \cellcolor{bestresult} 98 & \cellcolor{secondresult} 93 & 87 & 32 & 95 & \cellcolor{bestresult} 97 & \cellcolor{secondresult} 96 \\
Place Container Plate & 68 & 98 & \cellcolor{secondresult} 99 & \cellcolor{bestresult} 100 & 50 & \cellcolor{bestresult} 99 & \cellcolor{bestresult} 99 & \cellcolor{secondresult} 95 & 93 & 96 & \cellcolor{secondresult} 98 & \cellcolor{bestresult} 99 & 93 & 95 & \cellcolor{secondresult} 97 & \cellcolor{bestresult} 99 \\
Place Dual Shoes & 22 & \cellcolor{bestresult} 84 & 76 & \cellcolor{secondresult} 81 & 26 & \cellcolor{bestresult} 80 & \cellcolor{secondresult} 76 & 75 & 27 & \cellcolor{secondresult} 90 & \cellcolor{bestresult} 95 & \cellcolor{secondresult} 90 & 25 & 89 & \cellcolor{bestresult} 92 & \cellcolor{secondresult} 91 \\
Place Empty Cup & 59 & \cellcolor{secondresult} 99 & \cellcolor{bestresult} 100 & \cellcolor{secondresult} 99 & 63 & \cellcolor{secondresult} 99 & \cellcolor{bestresult} 100 & \cellcolor{bestresult} 100 & \cellcolor{secondresult} 75 & \cellcolor{bestresult} 100 & \cellcolor{bestresult} 100 & \cellcolor{bestresult} 100 & 61 & \cellcolor{secondresult} 98 & \cellcolor{bestresult} 100 & \cellcolor{bestresult} 100 \\
\addlinespace[2.5pt]
Place Fan & 4 & \cellcolor{secondresult} 94 & \cellcolor{bestresult} 96 & 93 & 5 & 91 & \cellcolor{bestresult} 95 & \cellcolor{secondresult} 94 & 40 & \cellcolor{bestresult} 90 & \cellcolor{bestresult} 90 & \cellcolor{secondresult} 87 & 33 & 76 & \cellcolor{bestresult} 91 & \cellcolor{secondresult} 85 \\
Place Mouse Pad & 29 & \cellcolor{secondresult} 70 & \cellcolor{bestresult} 77 & \cellcolor{bestresult} 77 & 29 & 69 & \cellcolor{secondresult} 78 & \cellcolor{bestresult} 81 & 25 & \cellcolor{secondresult} 83 & \cellcolor{bestresult} 86 & 82 & 26 & 81 & \cellcolor{secondresult} 90 & \cellcolor{bestresult} 91 \\
Place Object Basket & 34 & 81 & \cellcolor{secondresult} 84 & \cellcolor{bestresult} 87 & 33 & 84 & \cellcolor{secondresult} 87 & \cellcolor{bestresult} 91 & 62 & 78 & \cellcolor{bestresult} 85 & \cellcolor{secondresult} 82 & 55 & \cellcolor{bestresult} 90 & 88 & \cellcolor{secondresult} 89 \\
Place Object Scale & 49 & \cellcolor{secondresult} 89 & \cellcolor{bestresult} 90 & 86 & 48 & 90 & \cellcolor{bestresult} 92 & \cellcolor{secondresult} 91 & 59 & 83 & \cellcolor{bestresult} 94 & \cellcolor{secondresult} 93 & 43 & 79 & \cellcolor{secondresult} 88 & \cellcolor{bestresult} 93 \\
Place Object Stand & 69 & \cellcolor{secondresult} 97 & 94 & \cellcolor{bestresult} 98 & 65 & 91 & \cellcolor{bestresult} 93 & \cellcolor{secondresult} 92 & 54 & \cellcolor{bestresult} 96 & \cellcolor{secondresult} 95 & \cellcolor{secondresult} 95 & 56 & 89 & \cellcolor{bestresult} 97 & \cellcolor{secondresult} 95 \\
Place Phone Stand & \cellcolor{secondresult} 87 & \cellcolor{secondresult} 87 & \cellcolor{bestresult} 88 & \cellcolor{bestresult} 88 & 75 & \cellcolor{secondresult} 97 & \cellcolor{secondresult} 97 & \cellcolor{bestresult} 98 & 54 & 69 & \cellcolor{bestresult} 87 & \cellcolor{secondresult} 82 & 55 & 89 & \cellcolor{bestresult} 95 & \cellcolor{secondresult} 94 \\
Place Shoe & 26 & \cellcolor{bestresult} 87 & \cellcolor{secondresult} 85 & \cellcolor{bestresult} 87 & 36 & \cellcolor{secondresult} 91 & \cellcolor{bestresult} 96 & \cellcolor{bestresult} 96 & 64 & \cellcolor{secondresult} 97 & \cellcolor{bestresult} 99 & 95 & 56 & \cellcolor{secondresult} 94 & \cellcolor{bestresult} 98 & \cellcolor{bestresult} 98 \\
Press Stapler & 63 & \cellcolor{bestresult} 88 & 81 & \cellcolor{secondresult} 82 & 70 & \cellcolor{bestresult} 93 & 88 & \cellcolor{secondresult} 91 & 42 & 65 & \cellcolor{bestresult} 71 & \cellcolor{secondresult} 68 & 53 & 60 & \cellcolor{secondresult} 61 & \cellcolor{bestresult} 63 \\
Put Bottles Dustbin & 1 & \cellcolor{secondresult} 87 & 82 & \cellcolor{bestresult} 88 & 1 & 68 & \cellcolor{secondresult} 75 & \cellcolor{bestresult} 76 & 20 & 87 & \cellcolor{bestresult} 90 & \cellcolor{secondresult} 89 & 5 & 51 & \cellcolor{secondresult} 72 & \cellcolor{bestresult} 73 \\
Put Object Cabinet & 0 & 82 & \cellcolor{secondresult} 86 & \cellcolor{bestresult} 88 & 0 & 87 & \cellcolor{secondresult} 89 & \cellcolor{bestresult} 90 & 30 & \cellcolor{secondresult} 76 & \cellcolor{bestresult} 81 & \cellcolor{bestresult} 81 & 17 & 65 & \cellcolor{bestresult} 83 & \cellcolor{secondresult} 82 \\
\addlinespace[2.5pt]
Rotate QR Code & 20 & 84 & \cellcolor{bestresult} 90 & \cellcolor{secondresult} 86 & 22 & 78 & \cellcolor{bestresult} 84 & \cellcolor{secondresult} 81 & 66 & 65 & \cellcolor{bestresult} 89 & \cellcolor{secondresult} 87 & 66 & 60 & \cellcolor{bestresult} 83 & \cellcolor{secondresult} 79 \\
Scan Object & 6 & \cellcolor{secondresult} 86 & \cellcolor{bestresult} 87 & \cellcolor{bestresult} 87 & 4 & \cellcolor{bestresult} 88 & \cellcolor{secondresult} 83 & \cellcolor{secondresult} 83 & 44 & 38 & \cellcolor{secondresult} 74 & \cellcolor{bestresult} 82 & 46 & 45 & \cellcolor{bestresult} 84 & \cellcolor{secondresult} 83 \\
Shake Bottle & \cellcolor{bestresult} 100 & \cellcolor{bestresult} 100 & \cellcolor{bestresult} 100 & \cellcolor{bestresult} 100 & \cellcolor{secondresult} 99 & \cellcolor{bestresult} 100 & \cellcolor{bestresult} 100 & \cellcolor{bestresult} 100 & \cellcolor{secondresult} 96 & \cellcolor{bestresult} 100 & \cellcolor{bestresult} 100 & \cellcolor{bestresult} 100 & \cellcolor{bestresult} 100 & \cellcolor{secondresult} 98 & \cellcolor{bestresult} 100 & \cellcolor{bestresult} 100 \\
Shake Bottle Horizontally & \cellcolor{bestresult} 100 & \cellcolor{bestresult} 100 & \cellcolor{bestresult} 100 & \cellcolor{bestresult} 100 & \cellcolor{bestresult} 100 & \cellcolor{secondresult} 99 & \cellcolor{bestresult} 100 & \cellcolor{bestresult} 100 & \cellcolor{secondresult} 97 & \cellcolor{bestresult} 100 & \cellcolor{bestresult} 100 & \cellcolor{bestresult} 100 & \cellcolor{secondresult} 99 & \cellcolor{secondresult} 99 & \cellcolor{bestresult} 100 & \cellcolor{secondresult} 99 \\
Stack Blocks Three & 6 & \cellcolor{bestresult} 96 & 92 & \cellcolor{secondresult} 94 & 2 & \cellcolor{bestresult} 98 & \cellcolor{secondresult} 95 & \cellcolor{bestresult} 98 & 2 & \cellcolor{bestresult} 89 & 84 & \cellcolor{secondresult} 85 & 1 & 81 & \cellcolor{secondresult} 86 & \cellcolor{bestresult} 87 \\
Stack Blocks Two & \cellcolor{secondresult} 40 & \cellcolor{bestresult} 100 & \cellcolor{bestresult} 100 & \cellcolor{bestresult} 100 & \cellcolor{secondresult} 26 & \cellcolor{bestresult} 100 & \cellcolor{bestresult} 100 & \cellcolor{bestresult} 100 & 35 & \cellcolor{bestresult} 100 & \cellcolor{secondresult} 99 & \cellcolor{bestresult} 100 & 28 & \cellcolor{secondresult} 98 & \cellcolor{bestresult} 100 & \cellcolor{bestresult} 100 \\
Stack Bowls Three & 11 & \cellcolor{secondresult} 73 & \cellcolor{bestresult} 83 & \cellcolor{bestresult} 83 & 3 & \cellcolor{secondresult} 76 & \cellcolor{secondresult} 76 & \cellcolor{bestresult} 86 & 44 & \cellcolor{bestresult} 90 & \cellcolor{secondresult} 81 & \cellcolor{secondresult} 81 & 33 & 73 & \cellcolor{secondresult} 80 & \cellcolor{bestresult} 81 \\
Stack Bowls Two & 10 & 91 & \cellcolor{bestresult} 99 & \cellcolor{secondresult} 96 & 10 & 92 & \cellcolor{bestresult} 97 & \cellcolor{secondresult} 93 & 76 & 96 & \cellcolor{secondresult} 97 & \cellcolor{bestresult} 98 & 70 & 92 & \cellcolor{bestresult} 97 & \cellcolor{secondresult} 96 \\
Stamp Seal & 11 & 72 & \cellcolor{secondresult} 88 & \cellcolor{bestresult} 90 & 21 & 87 & \cellcolor{secondresult} 91 & \cellcolor{bestresult} 93 & 6 & 80 & \cellcolor{bestresult} 84 & \cellcolor{secondresult} 83 & 7 & 84 & \cellcolor{bestresult} 87 & \cellcolor{secondresult} 85 \\
Turn Switch & 28 & \cellcolor{bestresult} 76 & \cellcolor{secondresult} 75 & \cellcolor{secondresult} 75 & 23 & \cellcolor{secondresult} 81 & \cellcolor{secondresult} 81 & \cellcolor{bestresult} 83 & 26 & 30 & \cellcolor{secondresult} 31 & \cellcolor{bestresult} 32 & 25 & 35 & \cellcolor{secondresult} 37 & \cellcolor{bestresult} 40 \\
\midrule
\textbf{Avg.} & 41.2 & 89.7 & \cellcolor{secondresult} 91.1 & \cellcolor{bestresult} 91.3 & 40.4 & 89.1 & \cellcolor{secondresult} 90.8 & \cellcolor{bestresult} 90.9 & 49.5 & 83.3 & \cellcolor{bestresult} 88.8 & \cellcolor{secondresult} 87.7 & 47.3 & 81.0 & \cellcolor{bestresult} 87.8 & \cellcolor{secondresult} 87.2 \\
\bottomrule
\end{shadedtabular}
\endgroup

\end{table*}

\begin{table*}[p]
\centering
\begingroup
\footnotesize
\resulttable
\setlength{\tabcolsep}{1.5pt}
\begin{minipage}[c]{0.45\linewidth}
\captionsetup{type=table,width=\linewidth,skip=0pt}
\caption{\textbf{Real-world GR00T N1.7 performance at $N=4$.}
Rates in percent measure pucks returned on Hockey, successful episodes on Bottle and Conveyor, and time the car stays in view on Car.
Latency reports median model inference time in milliseconds on an RTX~4090.
We highlight the \resultranklegend{} values per column.}
\label{tab:real_world_native_engine}
\end{minipage}\hfill
\begin{minipage}[c]{0.52\linewidth}
\begin{shadedtabular}{\linewidth}{6}{l*{4}{S[table-format=2.0,round-precision=0]}S[table-format=2.2,round-precision=2]}
\toprule
Method & {Hockey $\uparrow$} & {Bottle $\uparrow$} & {Conveyor $\uparrow$} & {Car $\uparrow$} & {Latency $\downarrow$} \\
\midrule
Native & 6 & 18 & 0 & 12 & 46.99 \\
Native + engine & 12 & 36 & 14 & 16 & 28.77 \\
\addlinespace[1.6pt]
\tablemethod{\method{}} & \cellcolor{secondresult} 34 & \cellcolor{secondresult} 44 & \cellcolor{secondresult} 22 & \cellcolor{secondresult} 24 & \cellcolor{secondresult} 27.98 \\
\tablemethod{\methodplus{}} & \cellcolor{bestresult} 66 & \cellcolor{bestresult} 72 & \cellcolor{bestresult} 30 & \cellcolor{bestresult} 54 & \cellcolor{bestresult} 11.97 \\
\bottomrule
\end{shadedtabular}
\end{minipage}
\endgroup

\end{table*}

\subsection{Per-Task Results on RoboTwin~2.0}
\label{sec:supp_robotwin50}

Table~\ref{tab:robotwin50_results} breaks down Table~\ref{tab:wam_results} across all 50 RoboTwin~2.0 tasks.
Relative to ten-step Native, \method{} matches or exceeds success on 39 clean and 42 randomized Fast-WAM tasks and on 43 clean and 46 randomized OpenWAM tasks, with \methodplus{} tracking closely throughout.

The contrast with one-step Native is starkest on precision and bimanual tasks, where single-step denoising often collapses completely.
On clean Fast-WAM, for instance, \method{} lifts success from 0\% to 89\% on Open Microwave and 86\% on Put Object Cabinet, while on clean OpenWAM it raises Handover Block from 0\% to 96\%.

\subsection{Real-World Results with Native + Engine}
\label{sec:supp_real_world_native_engine}

\paragraph{Task performance at comparable latency.}
Following the four-step schedule of the original GR00T setup~{\backrefsetup{disable}\cite{nvidia2025gr00t}}, we evaluate all real-world policies at $N=4$ in Table~\ref{tab:real_world_native_engine}.
With only four sequential steps, the engine brings Native latency down to 28.77\,ms, nearly matching the 27.98\,ms of unoptimized \method{}.
Yet even at comparable latency, \method{} without the engine beats engine-accelerated Native on all four tasks, raising hockey from 12\% to 34\%, bottle grasping from 36\% to 44\%, conveyor stacking from 14\% to 22\%, and car visibility from 16\% to 24\%.
In real-world rollouts, we also observe smoother arm execution under \method{}, matching Figure~\ref{fig:command_continuity}.
Consistent with the mechanism analyzed in Section~\ref{sec:supp_sampling_study}, refining each planned action across consecutive observations lets the arm react smoothly to puck arrivals and car turns.

\paragraph{Removing the sequential bottleneck.}
Under the same engine, \methodplus{} advances all four states in one batched pass and cuts latency from 28.77\,ms to 11.97\,ms, well inside the 16.67\,ms control interval.
Removing the sequential bottleneck enables the pretrained GR00T N1.7 policy to handle these dynamic tasks, reaching 66\% on hockey, 72\% on bottle grasping, 30\% on conveyor stacking, and 54\% on car following.
Moreover, while $N=4$ leaves few sequential steps to replace, the latency gain of \method{} grows with $N$.
Each extra step adds a sequential pass for Native, whereas \method{} absorbs it in one batched pass, keeping latency nearly flat as Native scales linearly in Figure~\ref{fig:fastwam_scaling}.

\subsection{Closed-Loop Adaptation to Dynamic Goals}
\label{sec:supp_target_displacement}

Reusing intermediate denoising states across replanning steps raises the question of whether retained states slow adaptation when the goal moves during execution.
We evaluate OpenWAM on RoboTwin~2.0 Place Object Stand across 50 scenes and three matched random seeds per scene, yielding 150 episodes per condition.
Once the object is lifted, the target stand either stays unchanged, is reassigned at the same location to control for simulator state resets, or shifts by 8\,cm along the $x$-axis.
In Table~\ref{tab:target_displacement}, the unmoved control stays within 0.7\% of the unchanged rate for all methods, while under the 8\,cm shift \method{} reaches 66.0\% success versus 57.3\% for ten-step Native and 32.0\% for one-step Native.
Because every pass evaluates all $N$ candidates under $o_k$, outputs $X_N'=D_{N-1}$, and propagates $o_k$ updates to all retained chunks in Section~\ref{sec:parallel_reconstruction}, reactivity is preserved.

\begin{table}[!htbp]
\centering
\begingroup
\small
\setlength{\tabcolsep}{4pt}
\resulttable
\newsavebox{\targetdisptable}
\newcommand{\targetdisptabular}{%
\begin{tabular}{@{\hspace{3pt}}l<{\hspace{\tabcolsep}}c*{3}{R}}
\toprule
Method & {$N$} & {Unchanged} & {Unmoved} & {Moved} \\
\midrule
Native & 10 & \cellcolor{secondresult} 86.7 & \cellcolor{secondresult} 87.3 & \cellcolor{secondresult} 57.3 \\
Native & 1 & 54.7 & 54.7 & 32.0 \\
\tablemethod{\method{}} & 10 & \cellcolor{bestresult} 88.0 & \cellcolor{bestresult} 88.7 & \cellcolor{bestresult} 66.0 \\
\bottomrule
\end{tabular}%
}
\sbox{\targetdisptable}{\targetdisptabular}
\addtolength{\tabcolsep}{\dimexpr(\columnwidth-\wd\targetdisptable)/10\relax}
\sbox{\targetdisptable}{\targetdisptabular}
\begin{minipage}{\wd\targetdisptable}
\captionsetup{type=table}
\caption{\textbf{Closed-loop adaptation to goal shifts during execution.}
OpenWAM success rates (\%, $\uparrow$) on Place Object Stand across 150 episodes per condition.
For each condition, \resultranklegend{} rates are highlighted.}
\label{tab:target_displacement}
\usebox{\targetdisptable}
\end{minipage}
\endgroup

\end{table}

\subsection{Comparison of Parallel Update Formulations}
\label{sec:supp_reconstruction_choices}

Propagating step corrections through the local fixed-endpoint approximation outperforms both independent and cumulative Euler updates when all other pipeline components stay fixed.
Table~\ref{tab:reconstruction_choices} compares the three updates on Xiaomi Robotics 0 across Google Robot VM and VA under a shared random seed distinct from Table~\ref{tab:vla_results}.
\method{} reaches 89.2\% on VM and 76.6\% on VA, ahead of independent Jacobi updates at 88.5\% and 75.5\% and cumulative Euler updates at 85.8\% and 67.4\%.

This gap widens under the stronger visual variations of VA, where cumulative Euler trails \method{} by 9.2\% compared with 3.4\% on VM.
Consistent with Section~\ref{sec:supp_reconstruction}, that drop reflects applying $V_i$ away from its evaluation state $C_i$, whereas the gain of \method{} over independent updates reflects propagating corrections across intermediate chunks.
Unlike \emph{w/o parallel reconstruction} in Table~\ref{tab:component_ablation}, which freezes intermediate chunks at $C_i$ at 6.7\% VM and 8.7\% VA, Jacobi updates every chunk under $o_k$.

\begin{table}[!htbp]
\centering
\begingroup
\small
\setlength{\tabcolsep}{8pt}
\resulttable
\newsavebox{\reconchoicestable}
\newcommand{\reconchoicestabular}{%
\begin{tabular}{@{\hspace{3pt}}l<{\hspace{\tabcolsep}}*{2}{R}}
\toprule
Update formulation & {VM} & {VA} \\
\midrule
Euler & \yanze{85.8} & \yanze{67.4} \\
Jacobi & \cellcolor{secondresult} \yanze{88.5} & \cellcolor{secondresult} \yanze{75.5} \\
\tablemethod{\method{}} & \cellcolor{bestresult} \yanze{89.2} & \cellcolor{bestresult} \yanze{76.6} \\
\bottomrule
\end{tabular}%
}
\sbox{\reconchoicestable}{\reconchoicestabular}
\addtolength{\tabcolsep}{\dimexpr(\columnwidth-\wd\reconchoicestable)/6\relax}
\sbox{\reconchoicestable}{\reconchoicestabular}
\begin{minipage}{\wd\reconchoicestable}
\captionsetup{type=table}
\caption{\textbf{Comparison of parallel update formulations on Xiaomi Robotics 0.}
\yanze{Google Robot VM and VA success rates (\%,~$\uparrow$) under a shared random seed.}
For each column, \resultranklegend{} rates are highlighted.}
\label{tab:reconstruction_choices}
\usebox{\reconchoicestable}
\end{minipage}
\endgroup

\end{table}

\subsection{GPU Memory Analysis}
\label{sec:supp_peak_memory}

\begin{figure*}[!t]
\centering
\includegraphics[width=0.95\textwidth]{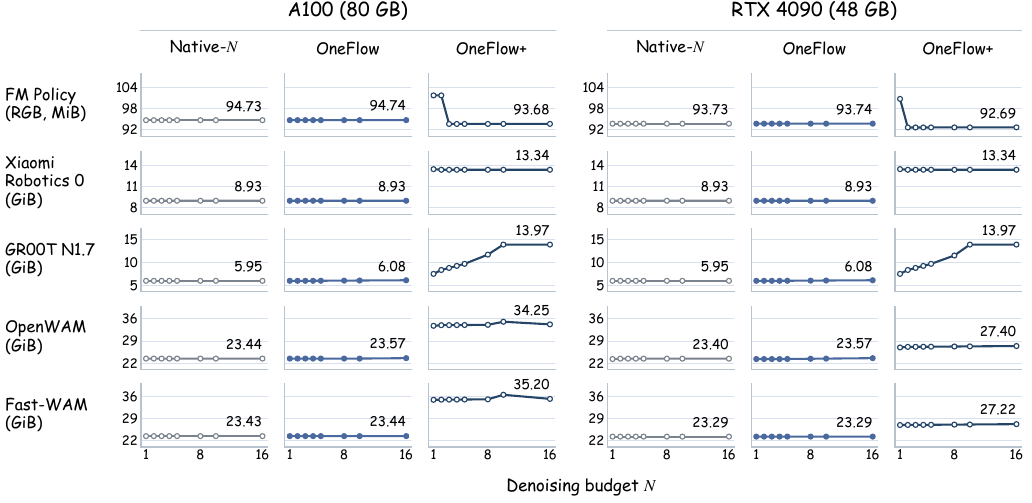}
\captionsetup{skip=4pt,justification=raggedright,singlelinecheck=false}
\caption[Peak allocated GPU memory across denoising budgets.]{\textbf{Peak allocated GPU memory across denoising budgets.}
We test five policies across eight budgets from $N=1$ to $16$ on an 80\,GB A100 and a 48\,GB workstation variant of the RTX~4090 using the inputs in Section~\ref{sec:supp_hardware_ablation}. Each point shows peak PyTorch allocation in a fresh process over the first request after reset and 32 steady-state requests. Each row shares a vertical scale, with labels at $N=16$.}
\label{fig:supp_peak_memory}
\par\smallskip
\includegraphics[width=0.95\textwidth]{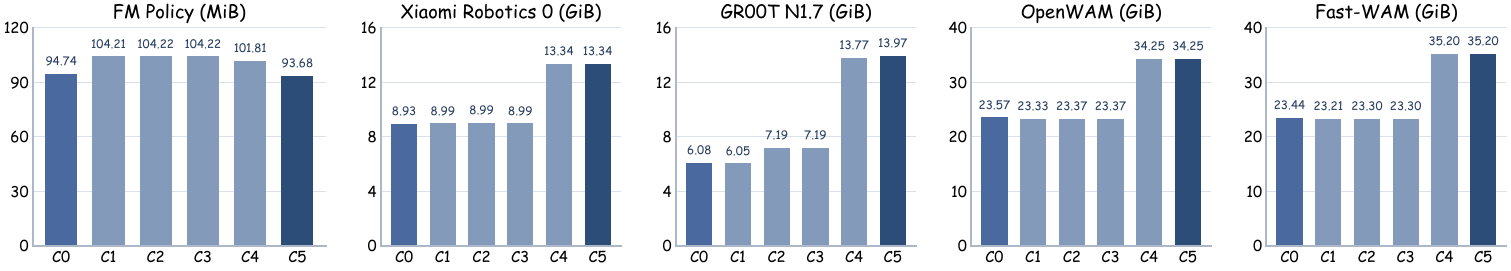}
\caption[Peak inference memory by engine stage.]{\textbf{Peak inference memory by engine stage.} Peak A100 memory at $N=16$ across Table~\ref{tab:hardware_ablation} stages: \method{} at C0, CUDA graphs at C1, invariant precomputation at C2, I/O optimization at C3, operator fusion at C4, and kernel autotuning for \methodplus{} at C5.}
\label{fig:engine_memory_stages}
\end{figure*}

\paragraph{Parallel denoising adds negligible memory.}
Across all five policies, eight budgets up to $N=16$, and both GPUs in Figure~\ref{fig:supp_peak_memory}, \method{} stays within 2.1\% of $N$-step sequential Native, denoted Native-$N$.
All $N$ chunks share policy weights and observation features, adding only action activations and states, with sixteen FP32 GR00T N1.7 chunks of shape $40\times132$ occupying 330\,KiB.

\paragraph{Engine overhead comes mainly from operator fusion.}
In contrast, \methodplus{} trades resident memory for low-latency replay, with Figure~\ref{fig:engine_memory_stages} isolating operator fusion at C4 as the primary cost at $N=16$.
From C0 through C3 on VLAs and WAMs, CUDA graphs at C1 and I/O optimization at C3 barely alter peak memory, whereas invariant precomputation at C2 raises GR00T N1.7 moderately.
The dominant jump occurs at C4 when fused kernels retain packed weight projections, while C5 autotuning changes VLA and WAM peaks little and lowers the RGB FM policy below C0.
In Figure~\ref{fig:supp_peak_memory}, \methodplus{} stays nearly flat across $N$ on four policies and rises on GR00T N1.7 from 7.49 to 13.97\,GiB due to cached timestep terms.
At $N=16$, the FM policy and both VLAs stay under 14\,GiB on standard 24\,GB GPUs, while OpenWAM and Fast-WAM drop from 34.25 and 35.20\,GiB on the A100 to 27.40 and 27.22\,GiB on the 48\,GB RTX~4090 under the portable profile without A100-specific resident kernels.

\begin{figure*}[!t]
\centering
\includegraphics[width=0.95\textwidth]{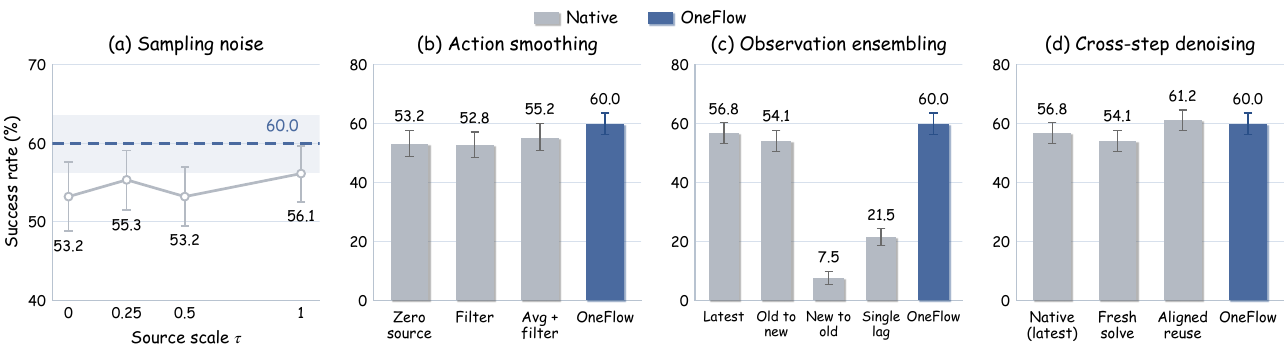}
\captionsetup{skip=3.5pt,justification=raggedright,singlelinecheck=false}
\caption[Sampling noise, action smoothing, observation ensembling, and cross-step denoising on RoboMimic.]{\textbf{Sampling noise, action smoothing, observation ensembling, and cross-step denoising on RoboMimic.}
\textbf{(a)}~Native scales fresh Gaussian source noise, with the dashed line marking \method{}.
\textbf{(b)}~Avg + filter averages overlapping action predictions before output filtering.
\textbf{(c)}~Native and \method{} share source noise, and single lag matches the distribution of observation ages.
\textbf{(d)}~Aligned reuse carries each unfinished chunk to the next replanning step, while fresh solves restart from source noise under the same observations and $3{+}4{+}3$ schedule.
Each setting runs 50 scenes per task over three random seeds, or one deterministic run, with 95\% bootstrap CIs over scenes.}
\label{fig:supp_sampling_controls}
\end{figure*}

\subsection{Why Can \method{} Outperform Native?}
\label{sec:supp_sampling_study}

Across several benchmarks, \method{} matches multi-step Native in one forward pass and often achieves higher success.
To understand what drives this gain, we run controlled ablations on the five state-based RoboMimic tasks with $H=16$, $E=4$, and $N=10$.
Unlike Table~\ref{tab:mfp_results}, where Native starts from zero at 53.2\% and \method{} uses $N=8$, both methods here use $N=10$ and share Gaussian source noise across three seeds per scene, reaching 60.0\% for \method{} versus 56.8\% for Native.
Because \method{} differs from Native in source noise, action smoothness, multi-observation conditioning, and cross-step state reuse, we isolate each factor through hypotheses H1--H4.

\paragraph{H1. Reduced sampling noise.}
Because \method{} reuses source noise across overlapping action steps, each replanning step introduces less fresh stochasticity than Native.
To test whether smaller fresh noise alone improves execution, we scale fresh Gaussian source noise in Native across $\tau\in\{0,0.25,0.5,1\}$.
In Figure~\ref{fig:supp_sampling_controls}(a), success varies non-monotonically between 53.2\% and 56.1\%, close to its 56.8\% rate under the shared noise seeds of \method{}.
Lowering fresh noise magnitude therefore fails to reproduce the gain, although it does not rule out effects from reusing correlated source noise across steps.\looseness=-1

\paragraph{H2. Action-level smoothing.}
Figure~\ref{fig:command_continuity} shows lower within-chunk variation and smaller boundary jumps for \method{}, suggesting smoother actions may aid success.
To isolate action smoothing without confounding sampling stochasticity, we filter deterministic zero-noise Native commands at $\tau=0$, either directly or after averaging overlapping predictions.
Calibrated on held-out scenes, both controls achieve lower within-chunk variation than \method{} on all five tasks and match its boundary jumps within 10\% on four.
In Figure~\ref{fig:supp_sampling_controls}(b), direct filtering lowers success from 53.2\% to 52.8\%, whereas averaging before filtering raises it from 53.2\% to 55.2\%, recovering part of the gap yet remaining below 60.0\%.\looseness=-1

\paragraph{H3. Temporal ensembling across observations.}
Because \method{} denoises each action across consecutive replanning steps, we next test whether aggregating past observations suffices when each chunk is still denoised from scratch.
To match the distribution of observation ages across the final three replanning steps at $H=16$, $E=4$, and $N=10$, Native denoises a fresh chunk using $o_{k-2}$ for three steps, $o_{k-1}$ for four, and $o_k$ for three.
In Figure~\ref{fig:supp_sampling_controls}(c), this chronological $3{+}4{+}3$ schedule drops to 54.1\%, reverse ordering collapses to 7.5\%, and sampling a single lagged observation per solve falls to 21.5\%, all below standard Native at 56.8\%.
Aggregating past observations when denoising from scratch degrades task success.\looseness=-1

\paragraph{H4. Denoising across replanning steps.}
In \method{}, earlier observations shape an intermediate flow state that subsequent observations continue to refine along the same denoising trajectory.
We isolate this effect with an aligned sequential Native control that keeps the exact source noise and $3{+}4{+}3$ schedule of H3, but starts denoising each chunk two replanning steps earlier and shifts the unfinished chunk by four positions after every four executed actions.
In Figure~\ref{fig:supp_sampling_controls}(d), this single change lifts success from 54.1\% to 61.2\%, cleanly outperforming both fresh solves and standard Native and matching the 60.0\% of \method{}.

\paragraph{Summary.}
Across these five RoboMimic tasks, the controls separate two distinct effects.
Lowering fresh noise magnitude and ensembling observations from scratch fail to improve over Native, while averaging and filtering actions raises zero-noise Native from 53.2\% to 55.2\% without reaching the 60.0\% of \method{}.
By contrast, under the same chronological observation schedule, carrying and continuing to refine aligned action chunks across replanning steps outperforms fresh solves and reproduces the success rate of \method{}, which the rolling pipeline builds directly into one-pass generation.\looseness=-1

\section{Limitations and Future Work}
\label{sec:supp_limitations}

\begin{itemize}[leftmargin=*,nosep,topsep=2pt,itemsep=2.5pt]
    \item \textbf{Test-time future video imagination.} Our WAM evaluation uses the official current-frame modes in Section~\ref{sec:supp_policy_interfaces}, accelerating action denoising. Extending diagonal parallelization to online multi-step video latents remains open because batching them across $N$ steps raises memory and compute sharply.
    \item \textbf{Onboard deployment.} Our engine targets desktop and server GPUs such as the RTX 4090 and A100, so deploying \methodplus{} on onboard hardware with tighter power and memory limits calls for lighter kernel schedules.
    \item \textbf{Horizon overlap and adaptive budgets.} \method{} requires overlapping horizons with $E<H$ and sequential initialization at reset while keeping $H$, $E$, and $N$ fixed. Extending reuse to non-overlapping horizons or adapting budgets online could save compute during steady motion while focusing refinement on contact-rich phases.
\end{itemize}
\FloatBarrier

\end{document}